\documentclass[acmtog]{acmart}
\AtBeginDocument{%
  }

\usepackage{booktabs}
\usepackage{multirow}

\usepackage{colortbl}

\definecolor{rank1}{RGB}{255,210,210}
\definecolor{rank2}{RGB}{255,225,190}
\definecolor{rank3}{RGB}{255,245,190}

\usepackage{listings}

\lstdefinestyle{prompt}{
    basicstyle=\ttfamily\small,
    breaklines=true,
    breakatwhitespace=false,
    columns=fullflexible,
    frame=single,
    framesep=5pt,
    xleftmargin=4pt,
    xrightmargin=4pt,
    backgroundcolor=\color{gray!5},
    rulecolor=\color{gray!40},
    showstringspaces=false,
    breakindent=0pt,
    breakautoindent=false,
}

\copyrightyear{2026}
\acmYear{2026}
\setcopyright{cc}
\setcctype{by}
\acmConference[SA Conference Papers '26]{SIGGRAPH Asia 2026 Conference Papers}{December 01--04, 2026}{Kuala Lumpur, Malaysia}
\acmBooktitle{SIGGRAPH Asia 2026 Conference Papers (SA Conference Papers '26), December 01--04, 2026, Kuala Lumpur, Malaysia}
\acmDOI{10.1145/3829340.3842290}
\acmISBN{979-8-4007-2842-6/2026/12}

\begin{document}

\title{RISE: Reconstructing Interactive 3D Scene from a Single Image}

\author{Xiaocong Zeng}
\email{zengxc3@mail2.sysu.edu.cn}
\orcid{0009-0006-1275-0628}
\affiliation{%
  \institution{Sun Yat-sen University}
  \city{Shenzhen}
  \state{Guangdong}
  \country{China}
}

\author{Zehuan Huang}
\email{huanngzh@gmail.com}
\orcid{0009-0002-1883-0777}
\affiliation{%
  \institution{VAST}
  \city{Beijing}
  \state{Beijing}
  \country{China}
}

\author{Yiran Qin}
\email{yiranqin@link.cuhk.edu.cn}
\orcid{0009-0008-4561-0685}
\affiliation{%
  \institution{The Chinese University of Hong Kong, Shenzhen}
  \city{Shenzhen}
  \state{Guangdong}
  \country{China}}

\author{Yihang Jiao}
\email{jiaoyh6@mail2.sysu.edu.cn}
\orcid{0009-0005-2644-8166}
\affiliation{%
  \institution{Sun Yat-sen University}
  \city{Shenzhen}
  \state{Guangdong}
  \country{China}
}

\author{Yuzhi Zhang}
\email{zhangyzh255@mail2.sysu.edu.cn}
\orcid{0009-0009-8731-5219}
\affiliation{%
  \institution{Sun Yat-sen University}
  \city{Shenzhen}
  \state{Guangdong}
  \country{China}
}

\author{Guangcong Wang}
\email{wanggc3@gmail.com}
\orcid{0000-0002-6627-814X}
\affiliation{%
  \institution{Great Bay University}
  \city{Dongguan}
  \state{Guangdong}
  \country{China}}

\author{Dongyang Kuang}
\email{kuangdy@mail.sysu.edu.cn}
\orcid{0000-0002-4862-7182}
\affiliation{%
  \institution{Sun Yat-sen University}
  \city{Zhuhai}
  \state{Guangdong}
  \country{China}
}

\author{Ruimao Zhang}
\authornote{Corresponding author.}
\email{ruimao.zhang@ieee.org}
\orcid{0000-0001-9511-7532}
\affiliation{%
  \institution{Sun Yat-sen University}
  \city{Shenzhen}
  \state{Guangdong}
  \country{China}
}

\renewcommand{\shortauthors}{Zeng et al.}

\begin{abstract}

Interactive 3D scenes serve as the foundational infrastructure for embodied AI, digital twins, and immersive metaverses, providing the essential physical and semantic substrate for realistic agent-environment interaction. 
While recent advances have made single-image 3D reconstruction increasingly feasible, existing methods still fail to directly reconstruct interactive scenes with part-level articulated structures for  fine-grained physical interactions.
The primary challenges lie in integrating fine-grained, interactable object modeling with holistic scene layouts, and in recovering detailed interactive properties from limited supervision.
To bridge this gap, we introduce the task of Single-Image 3D Interactive Scene Reconstruction, which aims to synthesize physically interactive 3D scenes directly from a single image. By unifying fine-grained object articulation with holistic scene synthesis, this task enables the efficient derivation of simulation-ready environments from real-world observations, representing a pivotal step toward the scalable creation of interactive digital worlds.
To solve the task, we propose \textit{RISE}, a unified framework that extends the coarse-to-fine 3D reconstruction pipeline into an interactive paradigm. 
The coarse stage reconstructs rough object geometry and scene layout, while the fine stage refines object geometry and appearance.
To infer interactive properties, we introduce a \textit{Generative Articulation Estimation (GAE)} module between the coarse and fine stages.
By extracting articulation parameters directly from compact coarse-stage representations, GAE efficiently recovers interactive properties while decoupling joint reasoning from entangled geometry. Furthermore, by reformulating articulation estimation as a 4D generative task, GAE leverages 3D priors to ensure geometric- and motion-aware predictions.
To evaluate reconstructed interactive scenes, we further introduce three sets of metrics that comprehensively assess scene reconstruction and interactive property recovery.
Experiments on both holistic interactive scene and single articulated object reconstruction demonstrate that our method generates high-quality interactable assets.
We further validate that the interactive scenes reconstructed by our framework significantly expand the data scaling capacity for downstream embodied AI applications.

\end{abstract}




\begin{teaserfigure}
  \includegraphics[width=\textwidth]{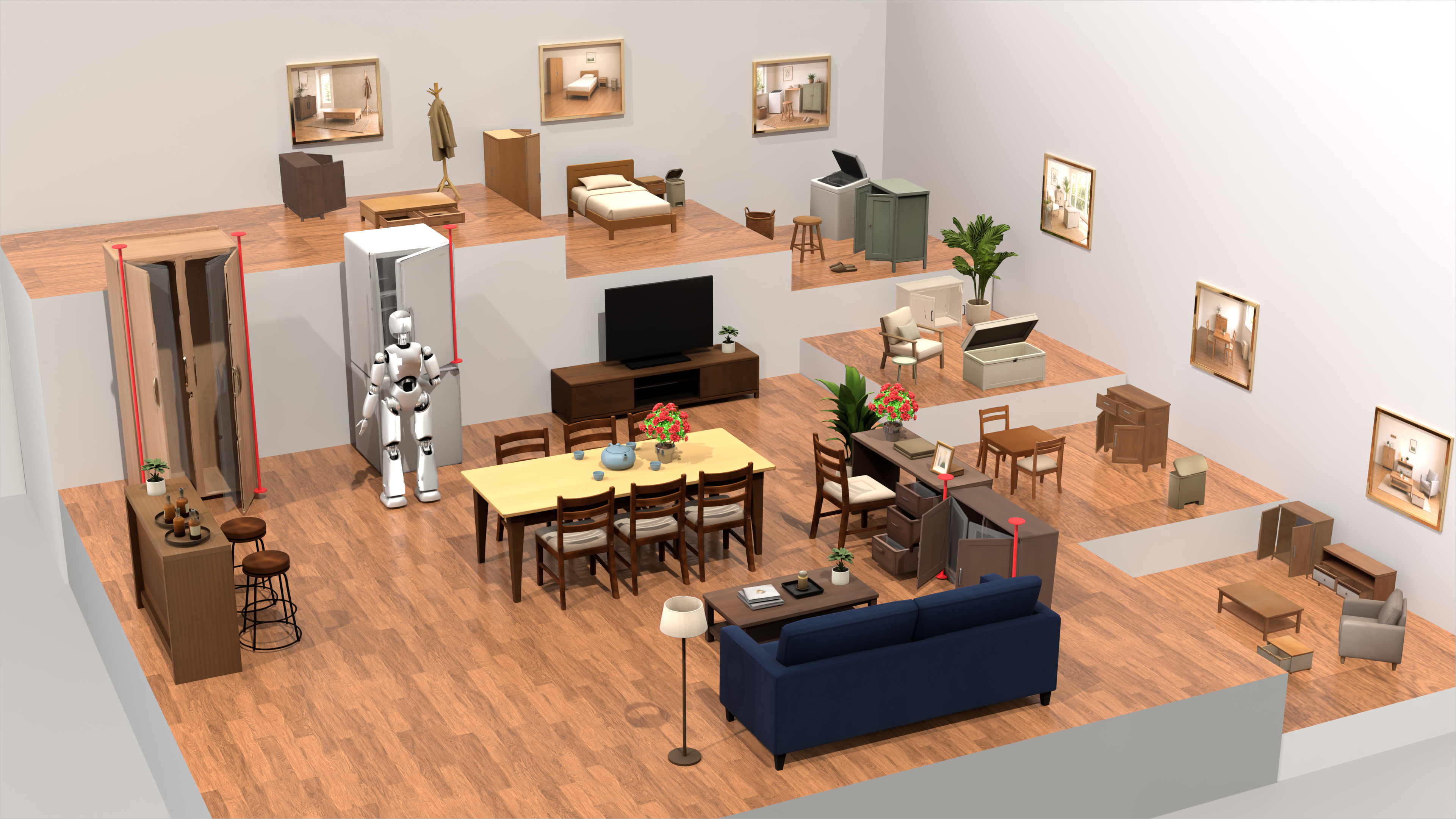}
  \caption{\textbf{RISE} brings interactive 3D scenes to life from a single image, faithfully reconstructing scene-level geometry and appearance while recovering part-level geometry and articulation for fine-grained interactions.
This establishes the physical and semantic substrate for embodied AI and immersive domains.
  }
  \label{fig:teaser}
\end{teaserfigure}

\maketitle

\section{Introduction}

Interactive 3D scenes constitute foundational infrastructure for embodied AI, digital twins, and immersive metaverses, enabling realistic agent-environment interactions in a physically grounded manner. However, manually authoring such scenes at scale remains prohibitively expensive, as equipping objects with functional, interactable parts and composing them into complex scenes demands substantial expert labor. This motivates automated reconstruction pipelines capable of efficiently deriving interactive 3D content directly from everyday observations, such as a single image.

While recent advances have made single-image 3D reconstruction increasingly feasible~\cite{xiang2025structured,hunyuan3d2025hunyuan3d,chen2025sam}, existing methods still fall short of reconstructing 3D scenes that support fine-grained physical interactions. 
To bridge these gaps, we introduce the task of \textit{Single-Image Interactive 3D Scene Reconstruction}. 
Given an RGB image of a real-world scene, this task aims to reconstruct an interaction-ready 3D scene representation that preserves the scene layout, realistic object geometry and appearance, while also recovering part-level interactive properties, including articulated part structures and their motion constraints. By integrating holistic scene reconstruction with fine-grained object articulation modeling, this task enables the scalable creation of interactive 3D environments from everyday visual observations, providing a crucial step toward realistic simulation environments for embodied AI and other interaction-intensive applications.

\begin{figure}
  \includegraphics[width=\columnwidth]{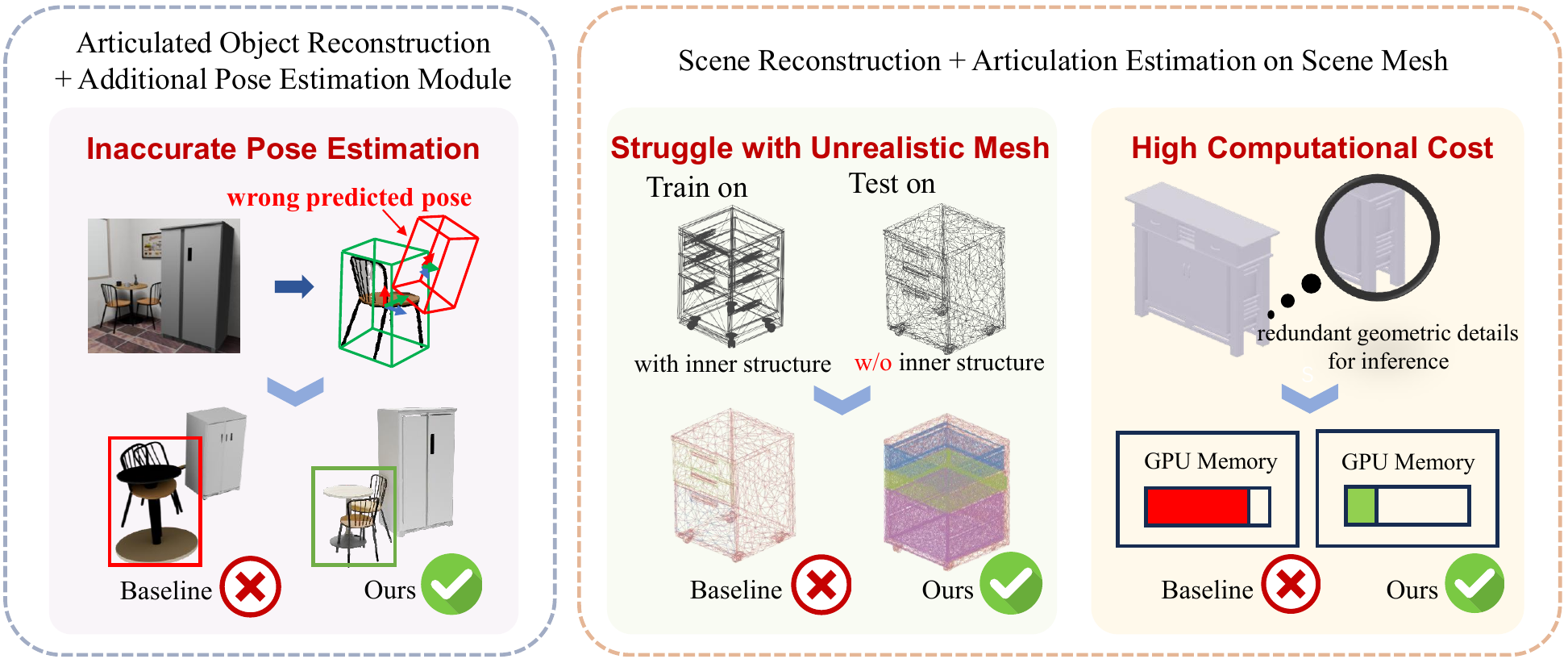}
  \caption{Naive adaptations of existing methods for interactive scene reconstruction often suffer from inaccurate pose estimation, struggle with unrealistic generated meshes, and incur high computational costs.}
  \label{fig:motivation}
\end{figure}

In practice, existing methods have failed to comprehensively address this task.
On the one hand, single-image scene reconstruction methods focus on recovering plausible scene geometry and layout, but typically do not model part-level interactive properties~\cite{huang2025midi,chen2025sam}. 
On the other hand, articulated object reconstruction methods focus on isolated interactable object reconstruction, creating a gap when directly extending them to scene-level reconstruction~\cite{liu2024survey}. 
As illustrated in Fig.~\ref{fig:motivation}, naively adapting these methods to reconstruct interactive scenes remains insufficient.
One straightforward adaptation is to first reconstruct an articulated object independently and then estimate its 6D pose in the scene.
However, this strategy is limited by the insufficient accuracy of the additional pose estimation module.
Another possible adaptation is to segment the reconstructed scene geometry and infer articulation properties for segmented regions.
However, segmentation-based methods~\cite{li2025particulate,qiu2025articulate} often struggle with AI-generated meshes, which lack realistic internal structures, and have difficulty recovering occluded structures from limited observations while incurring high computational cost when operating on high-resolution meshes.
These limitations highlight the need for a dedicated framework that can accurately, efficiently reconstruct interactive 3D scenes from a single image.

\begin{figure*}
  \includegraphics[width=\textwidth]{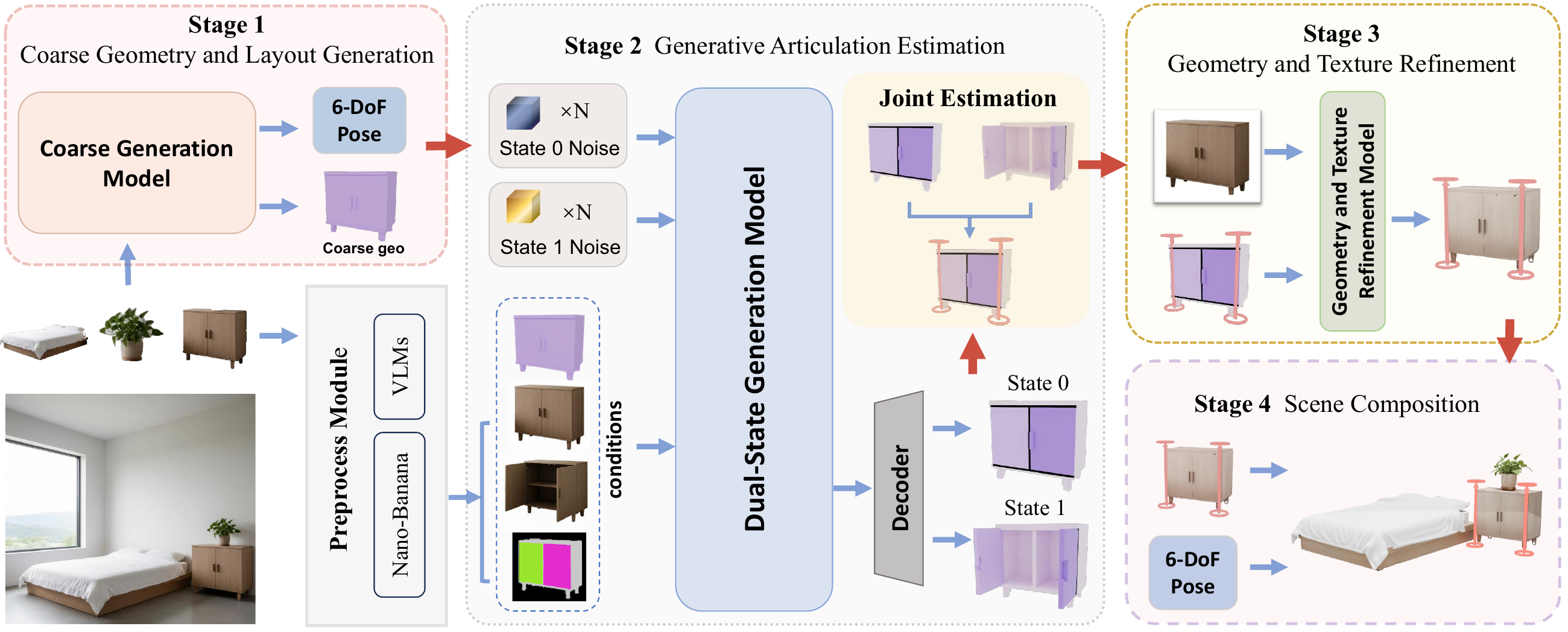}
  \caption{The four stages of the proposed RISE to realize interactive 3D scene reconstruction. 
  Starting from coarse object-level sparse voxels and 6-DoF poses predicted from the coarse stage, our \textbf{Generative Articulation Estimation (GAE)} generates dual-state part-level sparse voxels for articulated objects and recovers articulation attributes.  
The resulting part-level geometry is refined into textured, fine-grained meshes and assembled into the final interactive scene.}
  \label{fig:method}
\end{figure*}

In this paper, we propose \textit{RISE}, a simple baseline framework to address this task. RISE is a unified framework that seamlessly upgrades the coarse-to-fine 3D generation pipeline~\cite{xiang2025structured,chen2025sam} for interactive scene reconstruction. Specifically,  the coarse stage reconstructs rough object geometry and scene layout, while the fine stage refines object geometry and appearance. To infer interactive properties, we introduce a \textit{Generative Articulation Estimation (GAE)} module between the two stages. 
GAE infers articulated properties directly from compact coarse-stage outputs, decoupling articulation reasoning from entangled geometric details for lightweight inference while naturally inheriting the coarse-stage layout to bridge object-level articulation and scene-level reconstruction.
Moreover, to alleviate limited supervision, GAE reformulates articulation estimation as a 4D generative task between two articulation states, forming a more structure- and motion-aware way for accurate articulation estimation by leveraging 3D priors.

To comprehensively evaluate this new task, we introduce three sets of metrics that assess both scene reconstruction quality and interactive property recovery.
Our main contributions can be summarized as follows: (1) We introduce a new task, \emph{Single-Image Interactive 3D Scene Reconstruction}, and systematically design metrics to evaluate it. (2) We propose \textit{RISE}, a simple baseline framework for this task. In this framework, we introduce a \textit{Generative Articulation Estimation} module to achieve effective interactive property recovery. (3) Extensive experiments demonstrate that RISE achieves strong performance in both interactive scene reconstruction and single articulated object modeling, while also showing promising potential for downstream embodied AI applications.


\section{Related Work}

\subsection{3D Generation}

3D generation aims to synthesize realistic 3D content from conditions such as images or text, and has made remarkable progress in recent years. Recent 3D generation models have demonstrated strong capabilities in generating high-quality 3D objects~\cite{hunyuan3d2025hunyuan3d,li2025triposg,xiang2025structured,xiang2025native}. 
Built upon these object-level 3D generation models, subsequent works have further extended 3D generation toward more structured settings along two main directions. 
One direction focuses on part-level 3D generation, introducing explicit part decomposition to synthesize structured, part-aware 3D assets rather than monolithic objects~\cite{linpartcrafter,tangefficient,yang2025omnipart}.
However, this line of work does not explicitly model articulation mechanisms for physical interaction. 
The other direction extends object-centric generation to scene-level generation. 
PSDR-Room~\cite{yan2023psdr} reconstructs editable scenes from a single photo through 3D asset retrieval and differentiable rendering optimization.
MIDI~\cite{huang2025midi} implicitly models scene layout by generating SDF fields in a unified space, while SceneGen~\cite{meng2025scenegen} and SAM 3D~\cite{chen2025sam} adopt a coarse-to-fine 3D generation pipeline and explicitly model object poses.
However, although these methods can reconstruct scenes from sparse or even single-image observations, they primarily model static compositional scenes and are unable to recover finer-grained part-level structures or articulation mechanisms.

\subsection{Articulated Asset Reconstruction}

Articulated asset reconstruction aims to recover 3D assets with articulation properties for physical interactions. Existing methods can be broadly grouped into two main categories: optimization-based and feed-forward methods.
Optimization-based methods reconstruct articulated objects by jointly optimizing differentiable 3D representations and articulation parameters~\cite{liu2023paris,liu2025building,wu2025reartgs}, but they often require dense input observations and lengthy optimization.
In contrast, feed-forward methods follow a data-driven manner to directly reconstruct articulated objects from sparse observations.
Early methods generate abstract articulation structures conditioned on observed images~\cite{liusingapo,wudipo}, but rely on retrieved part geometry from asset libraries, which often limits shape consistency with the input.
Recent methods improve geometric fidelity either by fine-tuning existing 3D generation models to synthesize part geometry~\cite{chen2025artilatent,jin2025uniart,he2025spark,wang2025artgen,liu2026pact}, or by starting from object-level geometry and recovering articulation properties through part segmentation and articulation parameter prediction on it~\cite{li2025particulate,wang2026artllm,li2026monoart}.
Recent methods have further extended articulated asset modeling toward richer physical properties, including affordances~\cite{mo2021where2act,geng2023gapartnet}, material properties, and other interaction-related attributes, as explored in PhysX-3D~\cite{cao2026physx3d} and PhysX-Anything~\cite{cao2026physx}.
However, despite their relatively sparse input requirements, these methods remain confined to single articulated object reconstruction, leaving scene-level articulated reconstruction underexplored.
Several works on interactive scene understanding explore scene-level functionality and interactions~\cite{delitzas2024scenefun3d,corsetti2025functionality}, but focus on understanding existing 3D scenes rather than reconstructing.
Although several works have attempted to recover articulated scenes~\cite{xia2025drawer,huang2026react3d}, they typically depend on dense observations or ground-truth scene geometry, and their articulation estimation lacks robustness across diverse articulated scenarios. In contrast, our method targets interactive scene reconstruction directly from a single scene image without requiring such additional observations or geometric inputs.
Interactive 3D scenes are essential assets for robotics simulation platforms such as SAPIEN~\cite{Xiang_2020_SAPIEN} and Isaac Sim~\cite{mittal2025isaaclab}. Therefore, robust and efficient reconstruction of such scenes from real-world observations is important, which is the problem addressed in this work.

\begin{figure}[t]
  \includegraphics[width=\columnwidth]{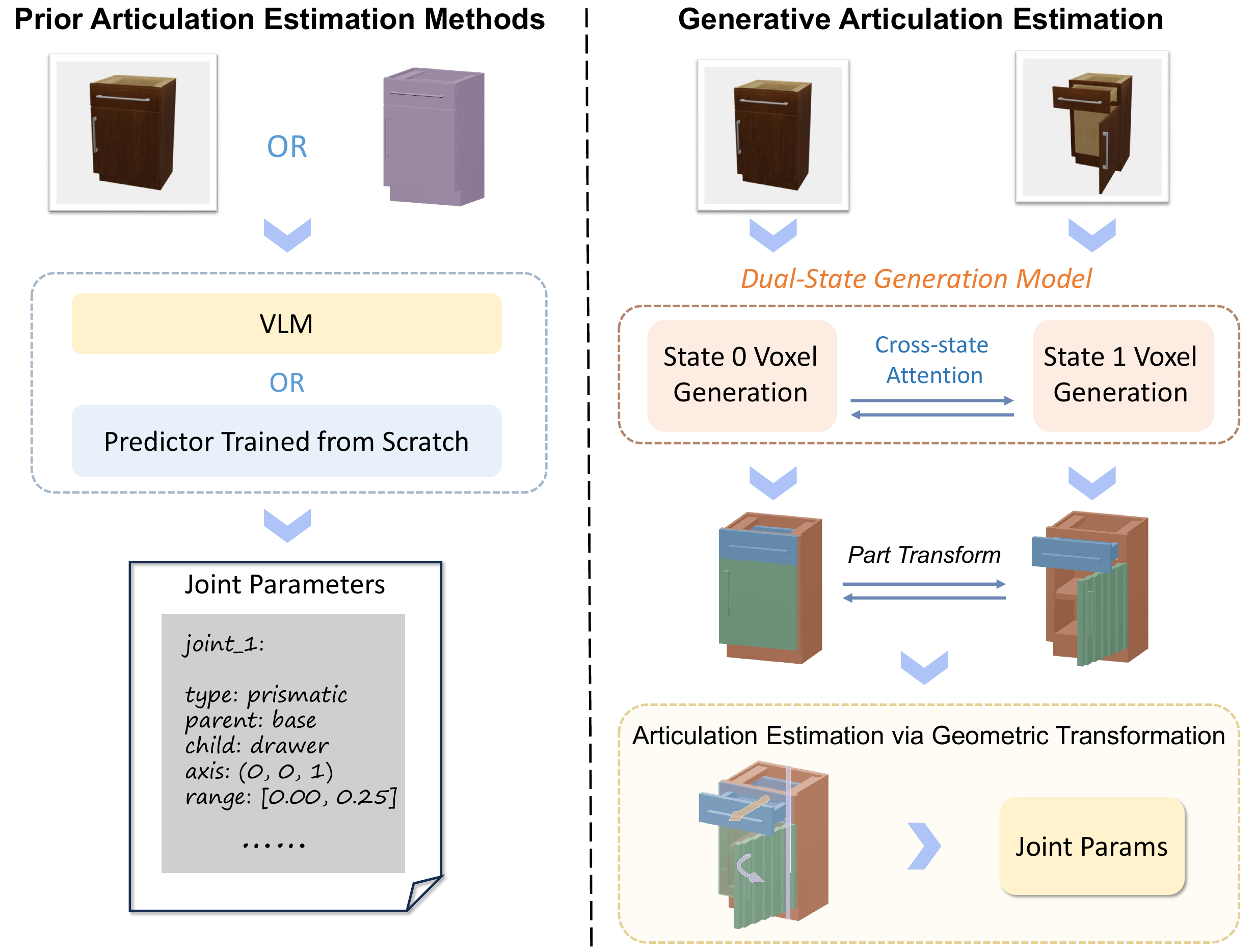}
  \caption{Comparison with prior articulation estimation methods. Prior methods often directly regress articulation parameters from single-state inputs using VLMs or train-from-scratch predictors, while GAE takes dual-state images as input, where one is generated by an AIGC model, generating two-state part-level voxels for geometric- and motion-aware parameter recovery.}
  \label{fig:insight}
\end{figure}

\section{Method}

\subsection{Preliminaries}
\label{method:preliminaries}

\subsubsection{Task Formulation}

Given a scene image $I$, our goal is to reconstruct an interactive 3D scene $\mathcal{S}$ that integrates scene geometry, appearance, and part-level articulation properties.
We represent $\mathcal{S}$ as a set of posed interactable objects 
    $\mathcal{S} = \{ (O_j, T_j) \}_{j=1}^{M},$
where 
$O_j$ denotes the 3D model of object $j$, and $T_j \in SE(3)$ is its 6-DoF pose in the scene.
Each object is decomposed into $K_j$ parts,
$O_j = \{P_i\}_{i=1}^{K_j}$, where each part
$P_i = \bigl(G_i, A_i\bigr)$ consists of its 3D model $G_i$ and articulation attributes $A_i$.
Static objects can be treated as a special case with a single fixed part.
The articulation attributes are represented as
$A_i = \{\tau_i,\, o_i,\, u_i,\, \rho_i\},$
where $\tau_i$ denotes the joint type (e.g., revolute, prismatic), $o_i \in \mathbb{R}^3$ is the joint origin, $u_i \in \mathbb{R}^3$ is the normalized joint axis direction, and $\rho_i = [\rho_{i}^{\min}, \rho_{i}^{\max}]$ specifies the motion range. 

\subsubsection{Coarse-to-fine 3D Generation Paradigm}
The coarse-to-fine 3D generation paradigm, introduced in TRELLIS~\cite{xiang2025structured}, decomposes 3D generation into coarse geometry generation and fine geometry-and-texture refinement. In the coarse stage, sparse voxels representing the coarse geometry are generated; in the fine stage, detailed local latent features are produced on the active voxels and decoded into high-quality 3D assets with rich geometric and appearance details. SAM 3D~\cite{chen2025sam} further extends this paradigm to scene generation by coherently predicting scene layouts at the coarse stage. While the original pipeline focuses on object-level modeling, the generated 3D representation is insufficient for fine-grained interaction such as "open the door" in embodied AI applications. We introduce a GAE module that seamlessly bridges the coarse and fine stages, 
extending the pipeline from object-level to part-level modeling and further injecting interactive properties.

\subsection{Interactive 3D scene reconstruction}
\label{method:complete_pipeline}

As illustrated in Fig.~\ref{fig:method}, RISE is a unified framework that extends the coarse-to-fine 3D generation pipeline to interactive 3D scene reconstruction. It first recovers the global scene layout and coarse object geometry in the coarse stage. To infer interactive properties, RISE introduces a GAE module that performs accurate and efficient articulation reasoning on the coarse geometry. The geometry and texture details are then refined in the fine stage, after which all reconstructed objects are composed into an interactive scene. The overall framework is detailed below.

\paragraph{Input preprocessing.}
Given the scene image $I$, we first apply SAM \cite{kirillov2023segment} to obtain object masks. For each cropped object, we employ a VLM to determine whether it is articulated. If the object is predicted to be articulated, we use Nano-Banana 2 to inpaint occluded regions and synthesize a second articulation-state image, forming the dual-state images. We further use Nano-Banana 2 to produce a part-level RGB segmentation image, which is converted into a discrete part segmentation map by clustering pixels with similar colors. This step provides the dual-state images $\{I_1, I_2\}$ and part segmentation masks $\mathcal{M}$ for the articulated objects.

\paragraph{Stage 1: Coarse geometry and layout generation.}
In this stage, preprocessed object images are fed into the coarse generation model to recover coarse object geometry $V_{\mathrm{ref}}$ and the corresponding object pose $T_j$ in the scene. 
The sparse voxel $V_{\mathrm{ref}}$ provides the geometric foundation for subsequent GAE inference, while the predicted pose determines the spatial placement of the object in the final scene.

\paragraph{Stage 2: Generative articulation estimation.}

The Generative Articulation Estimation module efficiently infers articulation structures on the coarse geometry $V_{\text{ref}}$. For each interactable object, GAE takes the coarse geometry $V_{\text{ref}}$, dual-state images $\{I_1,I_2\}$ and segmentation masks $\mathcal{M}$ as input, and uses a Dual-State Generation Model to generate dual-state sparse voxels of each object part. The articulation parameters can be recovered from part transformations between two states. We describe GAE in detail in Section~\ref{method:gae}.

\begin{figure*}
  \includegraphics[width=\textwidth]{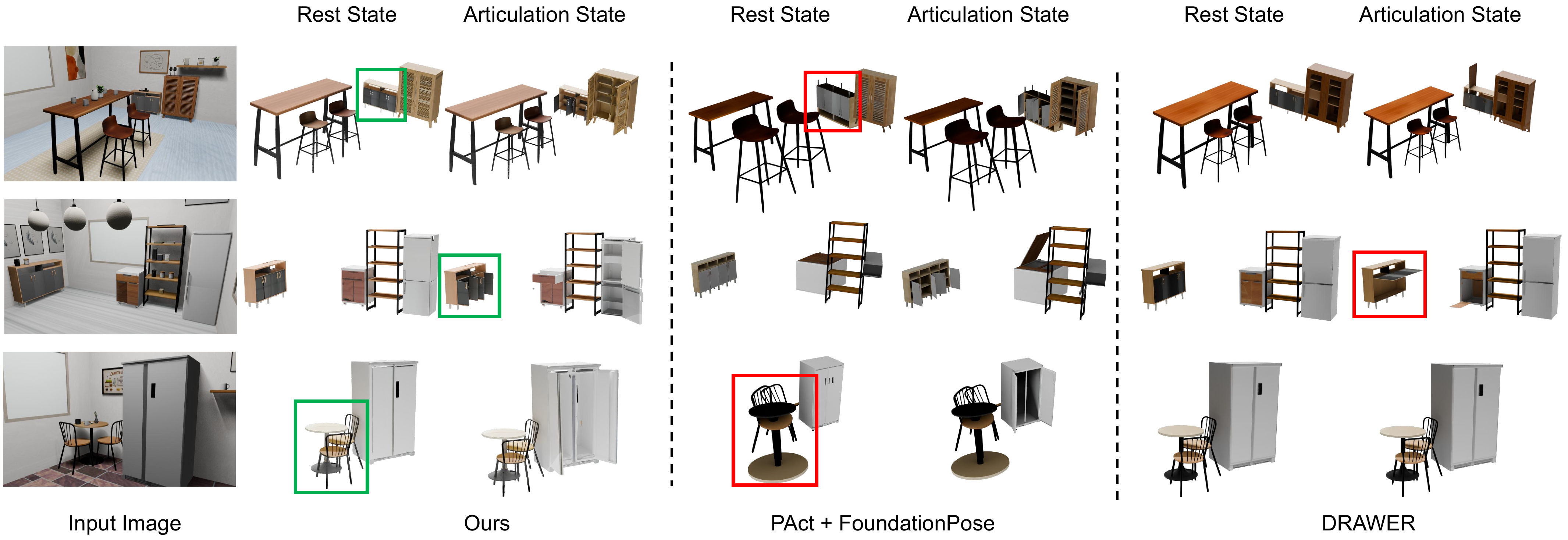}
  \caption{Qualitative comparison of interactive scene reconstruction on the evaluation data generated by SceneSmith. \textcolor{red}{Red} boxes highlight failure cases, while \textcolor{green}{green} boxes indicate successful cases.}
  \label{fig:qualitative_scene}
\end{figure*}

\begin{table*}[htbp]
  \centering
  \caption{Comparison with interactive scene reconstruction baselines.}
  \label{tab:scene_quan}
  \begin{tabular}{lccccccccc}
    \toprule
    \multirow{2}{*}{Method} &
      \multicolumn{2}{c}{Static Reconstruction} &
      \multicolumn{4}{c}{Scene Interactability} &
      \multicolumn{3}{c}{Object Usability} \\
    \cmidrule(lr){2-3} \cmidrule(lr){4-7} \cmidrule(lr){8-10}
    & RS-IoU$\uparrow$ & RS-CD$\downarrow$
    & AS-IoU$\uparrow$ & AS-CD$\downarrow$
    & AS-CLIP$\uparrow$ & AS-PSNR$\uparrow$
    & Use-L$\uparrow$ & Use-M$\uparrow$ & Use-S$\uparrow$ \\
    \midrule
    SAM 3D 
    & \cellcolor{rank3}0.400 & \cellcolor{rank2}0.106
    & \cellcolor{rank2}0.396 & \cellcolor{rank2}0.116
    & \cellcolor{rank1}0.941 & \cellcolor{rank3}24.55
    & 0 & 0 & 0 \\
    
    DRAWER 
    & \cellcolor{rank2}0.411 & \cellcolor{rank3}0.107
    & \cellcolor{rank3}0.385 & \cellcolor{rank2}0.116
    & \cellcolor{rank2}0.938 & 24.51
    & 0 & 0 & 0 \\
    
    SAM 3D + Particulate 
    & 0.338 & 0.119
    & 0.293 & 0.133
    & 0.934 & 23.99
    & 0 & 0 & 0 \\
    
    PAct + FoundationPose 
    & 0.103 & 0.260
    & 0.108 & 0.269
    & 0.885 & 21.32
    & \cellcolor{rank3}45.45\% & \cellcolor{rank3}18.18\% & 0 \\
    
    Ours + FoundationPose 
    & 0.132 & 0.339
    & 0.136 & 0.343
    & 0.893 & \cellcolor{rank2}24.58
    & \cellcolor{rank1}80\% & \cellcolor{rank1}70\% & \cellcolor{rank1}20\% \\
    
    Ours 
    & \cellcolor{rank1}0.416 & \cellcolor{rank1}0.075
    & \cellcolor{rank1}0.421 & \cellcolor{rank1}0.084
    & \cellcolor{rank3}0.937 & \cellcolor{rank1}26.21
    & \cellcolor{rank1}80\% & \cellcolor{rank1}70\% & \cellcolor{rank1}20\% \\
    \bottomrule
  \end{tabular}
\end{table*}

\paragraph{Stage 3: Geometry and texture refinement.} 
After articulation estimation, the part-level sparse voxels of the first state are forwarded to the 3D refinement model, while the second state is used only for articulation estimation. Conditioned on the inpainted original object crop, the refinement model jointly reconstructs detailed geometry and appearance to produce the final asset. For surfaces invisible in the input view, TRELLIS.2 completes plausible textures using the priors learned from large-scale textured 3D data.

\paragraph{Stage 4: Scene composition.}
Finally, all reconstructed interactable objects are assembled into the scene according to their predicted poses $\{T_j\}_{j=1}^{M}$, yielding 
$\hat{\mathcal{S}}=\{(\hat{O}_j,T_j)\}_{j=1}^{M}$.
The resulting scene preserves the global layout while endows objects with part-level structure and interactive articulation structures.


\subsection{Generative Articulation Estimation}
\label{method:gae}

As illustrated in Fig.~\ref{fig:insight}, \textit{Generative Articulation Estimation} directly infers articulation properties on coarse geometry by reformulating articulation estimation as a 4D generative task.

\begin{figure*}
  \includegraphics[width=\textwidth]{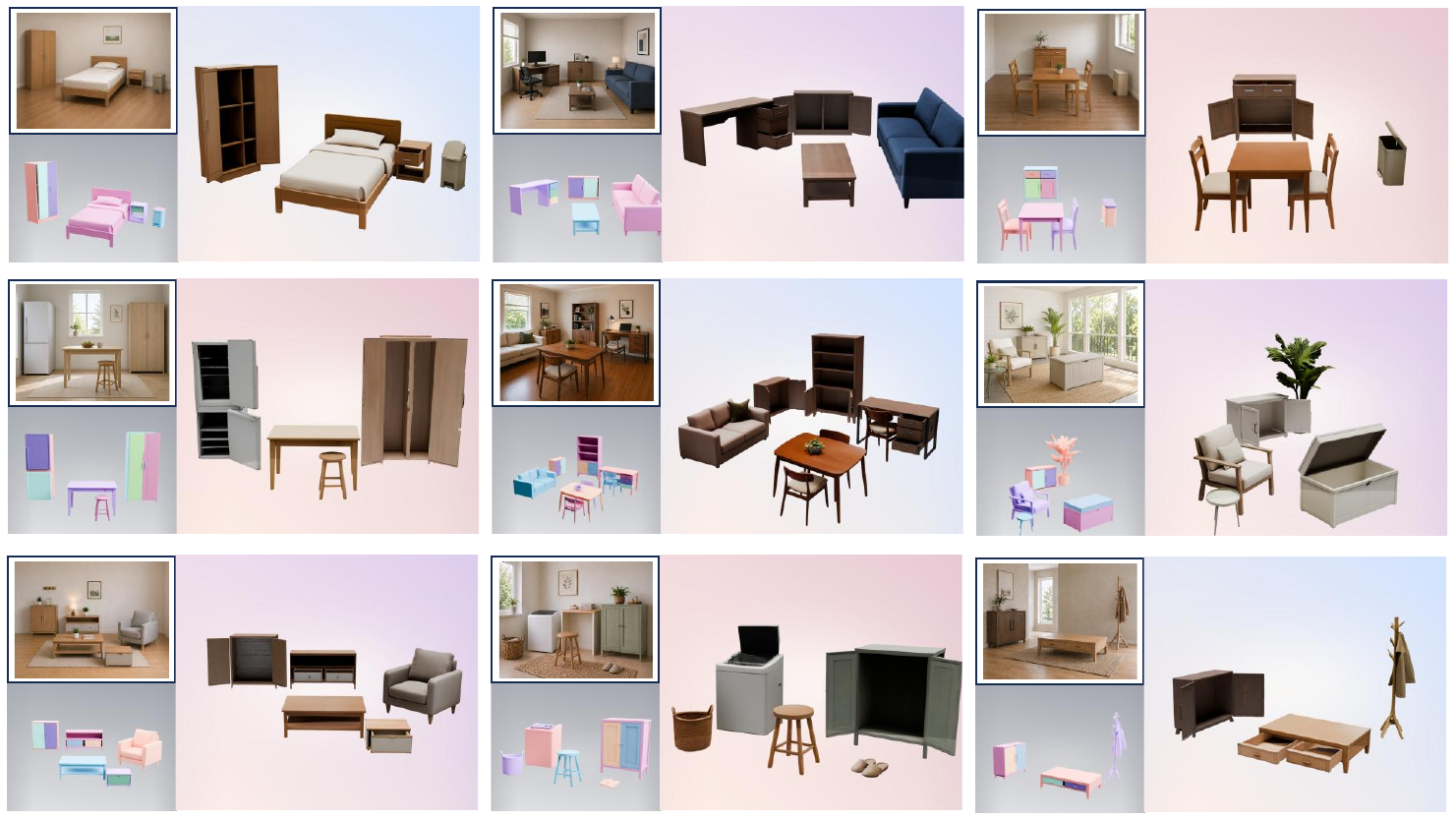}
  \caption{Qualitative results of our method on real-world images.}
  \label{fig:scene_demo}
\end{figure*}

\subsubsection{Dual-state Part-level Voxel Generation} 

We introduce a Dual-State Generation Model for dual-state part-level voxel generation, which is adapt from a pretrained 3D sparse voxel generation model with an MM-DiT architecture. This model contains two stream input. 
Concretely, for each object $O_j$, we maintain $2K_j$ latent variables corresponding to the $K_j$ parts under the two articulation states, each initialized from Gaussian noise $\mathcal{N}(0,\mathbf{I})$. 
And we obtain the clean reference voxel latent $z_{\text{ref}}^j$ by encoding the coarse geometry $V_{\text{ref}}^j$ through the sparse structure VAE of TRELLIS~\cite{xiang2025structured}. 
The noisy part latents are concatenated with the clean reference voxel latent $z_{\mathrm{ref}}^{j}$ to form the voxel stream,
\[
X_{\mathrm{vox}}^{j}=
\mathrm{Concat}\!\left(
\{z_{i,1}^{j}\}_{i=1}^{K_j},
\{z_{i,2}^{j}\}_{i=1}^{K_j},
z_{\mathrm{ref}}^{j}
\right).
\]
Cross-state part correspondence is enforced during training by assigning the two states of the same part to aligned latent positions with corresponding positional encodings and supervision, rather than relying on post-hoc matching.
For visual stream, the dual-state images $\{I_1^j,I_2^j\}$ are encoded by DINOv2 \cite{oquab2024dinov2} to extract visual features $\{f_1^j,f_2^j\}$ that capture motion cues. The segmentation mask $\mathcal{M}^j$ is converted into an embedding sequence $e^j$ by mapping each pixel's part label to its corresponding learnable embedding.
We then concatenate the dual state image features and the segmentation-derived part embeddings along the sequence dimension
\[
X_{\mathrm{img}}^{j}=\mathrm{Concat}\!\left(f_1^{j},\,f_2^{j},\,e^{j}\right).
\]
The two streams are processed by MM-DiT with unified self-attention, allowing each part latent to interact with the global reference geometry, state-dependent motion cues, explicit part structure, and its counterpart in the other articulation state. Starting from the noisy latent variables, the model generates the part voxel latents
\[
\left\{\hat{z}_{i,1}^{j},\hat{z}_{i,2}^{j}\right\}_{i=1}^{K_j}
=
\mathcal{G}_{\theta}\!\left(
X_{\mathrm{vox}}^{j},\,X_{\mathrm{img}}^{j}
\right).
\]
The generated latent part voxels are then decoded by the voxel decoder to get the part voxels,
$ \hat{V}_{i,s}^{j}=\mathcal{D}_{\mathrm{vox}}\!\left(\hat{z}_{i,s}^{j}\right), \qquad s\in\{1,2\}. $



\subsubsection{Geometry-Aware Articulation Recovery}

Given the generated dual-state part voxels $\hat{V}_{i,1}^{j}$ and $\hat{V}_{i,2}^{j}$, we recover the articulation parameters by estimating the geometric transformation between $\hat{V}_{i,1}^{j}$ and $\hat{V}_{i,2}^{j}$. Specifically, we convert them to voxelized point sets $\mathcal{P}_{i,1}^{j}$ and $\mathcal{P}_{i,2}^{j}$, and recover articulation attributes by fitting three motion hypotheses: fixed, prismatic, and revolute.
The fixed hypothesis serves as a no-motion baseline, measured by the symmetric Chamfer distance between the two states. For the prismatic hypothesis, we initialize the translation with RANSAC and refine it by minimizing the symmetric alignment error:
\[
E_{\mathrm{pri}}\!\left(\mathbf{t}_i^{j}\right)
=
E_{\mathrm{ch}}
\left(
\mathcal{P}_{i,1}^{j}+\mathbf{t}_i^{j},
\mathcal{P}_{i,2}^{j}
\right),
\]
where $E_{\mathrm{ch}}$ denotes the symmetric Chamfer alignment error.
For the revolute hypothesis, we estimate a rotation axis $\hat{u}_i^{j}$, a pivot point $\hat{o}_i^{j}$, and a rotation angle $\alpha_i^{j}$. We first extract a contact region $\mathcal{C}_i^{j}$ using points with small cross-state nearest-neighbor distances, and use it to initialize and refine the axis and pivot by minimizing
\[
\begin{aligned}
E_{\mathrm{rev}}
=&\;
E_{\mathrm{ch}}
\left(
\mathcal{R}
\left(
\alpha_i^{j},\hat{u}_i^{j},\hat{o}_i^{j}
\right)
\mathcal{P}_{i,1}^{j},
\mathcal{P}_{i,2}^{j}
\right) \\
&+
\lambda_c
\sum_{\mathbf{q}\in\mathcal{C}_i^{j}}
\mathrm{dist}
\left(
\mathbf{q},
\ell(\hat{u}_i^{j},\hat{o}_i^{j})
\right),
\end{aligned}
\]
where $\ell(\hat{u}_i^{j},\hat{o}_i^{j})$ denotes the estimated rotation axis.

We select the final motion model by comparing the error reduction of the prismatic and revolute hypotheses against the fixed baseline. If neither provides sufficient improvement, the part is classified as fixed; otherwise, the better-fitting hypothesis determines the joint type. The final articulation attributes $\hat{A}_i^{j}=\{\hat{\tau}_i^{j},\hat{o}_i^{j},\hat{u}_i^{j},\hat{\rho}_i^{j}\}$ are obtained from the selected model, where $\hat{\rho}_i^{j}$ is derived from the recovered translation magnitude or rotation angle.

\subsubsection{Training}
We fine-tune the Dual-State Generation Model with the standard flow-matching loss. To improve robustness against unrealistic AI-generated coarse geometry, which often lacks internal structures, we augment the training data by randomly dropping internal voxels from the input coarse geometry. This strategy effectively enhances the model’s robustness.

\begin{table*}[htbp]
  \centering
  \caption{Comparison with articulated object reconstruction baselines.}
  \label{tab:object}
  \begin{tabular}{lcccccccc}
    \toprule
    \multirow{2}{*}{Method} &
      \multicolumn{6}{c}{Geometry} &
      \multicolumn{2}{c}{Appearance} \\
    \cmidrule(lr){2-7} \cmidrule(lr){8-9}
    & RS-$d_{\text{gIoU}}\downarrow$ & RS-$d_{\text{cDist}}\downarrow$ & RS-$d_{\text{CD}}\downarrow$ & AS-$d_{\text{gIoU}}\downarrow$
    & AS-$d_{\text{cDist}}\downarrow$ & AS-$d_{\text{CD}}\downarrow$ & O-CLIP$\uparrow$ & O-PSNR$\uparrow$ \\
    \midrule
    Art-Anything~\cite{le2024articulate} & 1.553 & 0.303 & 0.239 & 1.359 & 0.326 & 0.273 & 0.827 & \cellcolor{rank2}15.62 \\
    SINGAPO~\cite{liusingapo} & 0.593 & \cellcolor{rank3}0.117 & \cellcolor{rank3}0.076 & 0.638 & \cellcolor{rank3}0.177 & 0.129 & \cellcolor{rank3}0.872 & 14.86 \\
    DIPO~\cite{wudipo} & \cellcolor{rank3}0.565 & 0.118 & \cellcolor{rank3}0.076 & \cellcolor{rank3}0.604 & 0.181 & \cellcolor{rank3}0.127 & 0.871 & 15.06 \\
    PhysX-3D~\cite{cao2026physx3d} & 0.764 & 0.281 & 0.186 & 0.861 & 0.377 & 0.262 & 0.795 & 13.44 \\
    PhysX-Anything~\cite{cao2026physx} & 1.127 & 0.400 & 0.258 & 1.102 & 0.490 & 0.335 & 0.823 & 13.43 \\
    Particulate~\cite{li2025particulate} & 0.828 & 0.316 & 0.215 & 0.888 & 0.453 & 0.313 & 0.825 & 14.66 \\
    PAct~\cite{liu2026pact} & \cellcolor{rank1}0.339 & \cellcolor{rank1}0.053 & \cellcolor{rank1}0.044 & \cellcolor{rank1}0.473 & \cellcolor{rank2}0.135 & \cellcolor{rank2}0.111 & \cellcolor{rank2}0.883 & \cellcolor{rank3}15.28 \\
    Ours & \cellcolor{rank2}0.434 & \cellcolor{rank2}0.068 & \cellcolor{rank2}0.050 & \cellcolor{rank2}0.497 & \cellcolor{rank1}0.120 & \cellcolor{rank1}0.086 & \cellcolor{rank1}0.885 & \cellcolor{rank1}17.42 \\
    \bottomrule
  \end{tabular}
\end{table*}

\begin{table*}[htbp]
  \centering
  \caption{Ablation studies of articulated object reconstruction.}
  \label{tab:ablation}
  \begin{tabular}{lcccccccc}
    \toprule
    \multirow{2}{*}{Method} &
      \multicolumn{6}{c}{Geometry} &
      \multicolumn{2}{c}{Appearance} \\
    \cmidrule(lr){2-7} \cmidrule(lr){8-9}
    & RS-$d_{\text{gIoU}}\downarrow$ & RS-$d_{\text{cDist}}\downarrow$ & RS-$d_{\text{CD}}\downarrow$ & AS-$d_{\text{gIoU}}\downarrow$
    & AS-$d_{\text{cDist}}\downarrow$ & AS-$d_{\text{CD}}\downarrow$ & O-CLIP$\uparrow$ & O-PSNR$\uparrow$ \\
    \midrule
    Full method & \cellcolor{rank1}0.434 & \cellcolor{rank1}0.068 & \cellcolor{rank1}0.050 & \cellcolor{rank1}0.497 & \cellcolor{rank1}0.120 & \cellcolor{rank1}0.086 & \cellcolor{rank1}0.885 & \cellcolor{rank1}17.42 \\
    w/o aug & 0.528 & 0.109 & 0.077 & \cellcolor{rank3}0.571 & \cellcolor{rank3}0.159 & 0.114 & 0.881 & 17.07 \\
    w/o cross-state attn & \cellcolor{rank3}0.515 & \cellcolor{rank3}0.099 & \cellcolor{rank3}0.067 & 0.624 & 0.193 & 0.144 & 0.881 & \cellcolor{rank3}17.22 \\
    w/o reference object voxel & 0.596 & 0.125 & 0.078 & 0.608 & 0.165 & \cellcolor{rank3}0.111 & \cellcolor{rank2}0.882 & 16.56 \\
    w/o dual-state image & 0.529 & 0.109 & 0.076 & 0.612 & 0.191 & 0.139 & 0.876 & 16.86 \\
    w/o segmentation & \cellcolor{rank2}0.460 & \cellcolor{rank2}0.075 & \cellcolor{rank2}0.052 & \cellcolor{rank2}0.513 & \cellcolor{rank2}0.129 & \cellcolor{rank2}0.090 & \cellcolor{rank2}0.882 & \cellcolor{rank2}17.31 \\
    \bottomrule
  \end{tabular}
\end{table*}

\subsection{Interactive 3D Scene Evaluation}
To systematically evaluate this new task, static scene reconstruction metrics alone are insufficient. A comprehensive evaluation should assess static reconstruction quality, scene interactability, and the usability of interactable objects in the scene.

For static reconstruction quality, we adopt \textbf{RS-IoU}~$\uparrow$ and \textbf{RS-CD}~$\downarrow$. 
\textbf{RS-IoU} measures the mean 3D IoU between predicted and ground-truth object AABBs in the static scene under the rest state, while \textbf{RS-CD} measures the Chamfer Distance between point clouds sampled from the predicted and ground-truth static scenes. 

For scene interactability, we assess the overall scene geometric and visual quality under multiple articulation states.
For geometric quality, we report \textbf{AS-IoU}~$\uparrow$ and \textbf{AS-CD}~$\downarrow$, computed as the average 3D IoU between predicted and ground-truth object AABBs, and the average Chamfer Distance between predicted and ground-truth scene point clouds across all articulation states.
For visual quality, we report \textbf{AS-CLIP}~$\uparrow$ and \textbf{AS-PSNR}~$\uparrow$, computed as the average CLIP similarity and PSNR between rendered predicted and ground-truth scenes over multiple viewpoints and articulation states. 
These metrics reflect the accuracy of reconstructed scene interactability, since they go beyond static scene evaluation and require accurate recovery of part-level articulation parameters.

For the usability of interactable objects in the scene, we propose object usability metrics under three criteria: loose, medium, and strict, denoted as \textbf{Use-L}, \textbf{Use-M}, and \textbf{Use-S}~$\uparrow$, respectively. 
For each criterion, we define a set of thresholds over the object-level articulation modeling metrics introduced in Section~\ref{sec:object_exp}. 
An articulated object is deemed usable only if all corresponding metrics satisfy their respective thresholds under that criterion. 
The final usability score is computed as the percentage of usable articulated objects among all articulated objects in the scene.

\section{Experiments}

In this section, we evaluate our method on interactive 3D scene reconstruction. We first assess the overall scene reconstruction quality and interactability. Furthermore, to validate the effectiveness of detailed in-scene articulation modeling, we also evaluate our method on single articulated object reconstruction. Finally, we demonstrate its potential for downstream embodied AI applications.

\paragraph{Implementation Details.}
The Dual-State Generation Model is initialized from our image-to-3D sparse voxel generation model pretrained on a large number of image-voxel pairs. 
We use \textit{PartNet-Mobility}~\cite{Xiang_2020_SAPIEN} dataset to finetune this model. The dataset is split into training and test sets, where the test set is used for single articulated object reconstruction evaluation. We further incorporate the augmented data constructed by SINGAPO~\cite{liusingapo} for training, resulting in 3536 training samples in total.
Additionally, the Coarse Generation Model is initialized from SAM 3D~\cite{chen2025sam}, while the Geometry and Texture Refinement Model is initialized from TRELLIS.2~\cite{xiang2025native}. We set the voxel resolution to $64^3$ and the maximum number of parts to 12.

\paragraph{Evaluation Input Settings.}
For scene-level evaluation, we use ground-truth object masks for quantitative experiments and SAM-generated object masks for qualitative experiments, while the part masks and dual-state images are generated by our preprocessing pipeline in both settings. For single-object evaluation, we use ground-truth part masks and dual-state images as input.

\begin{figure*}
  \includegraphics[width=\textwidth]{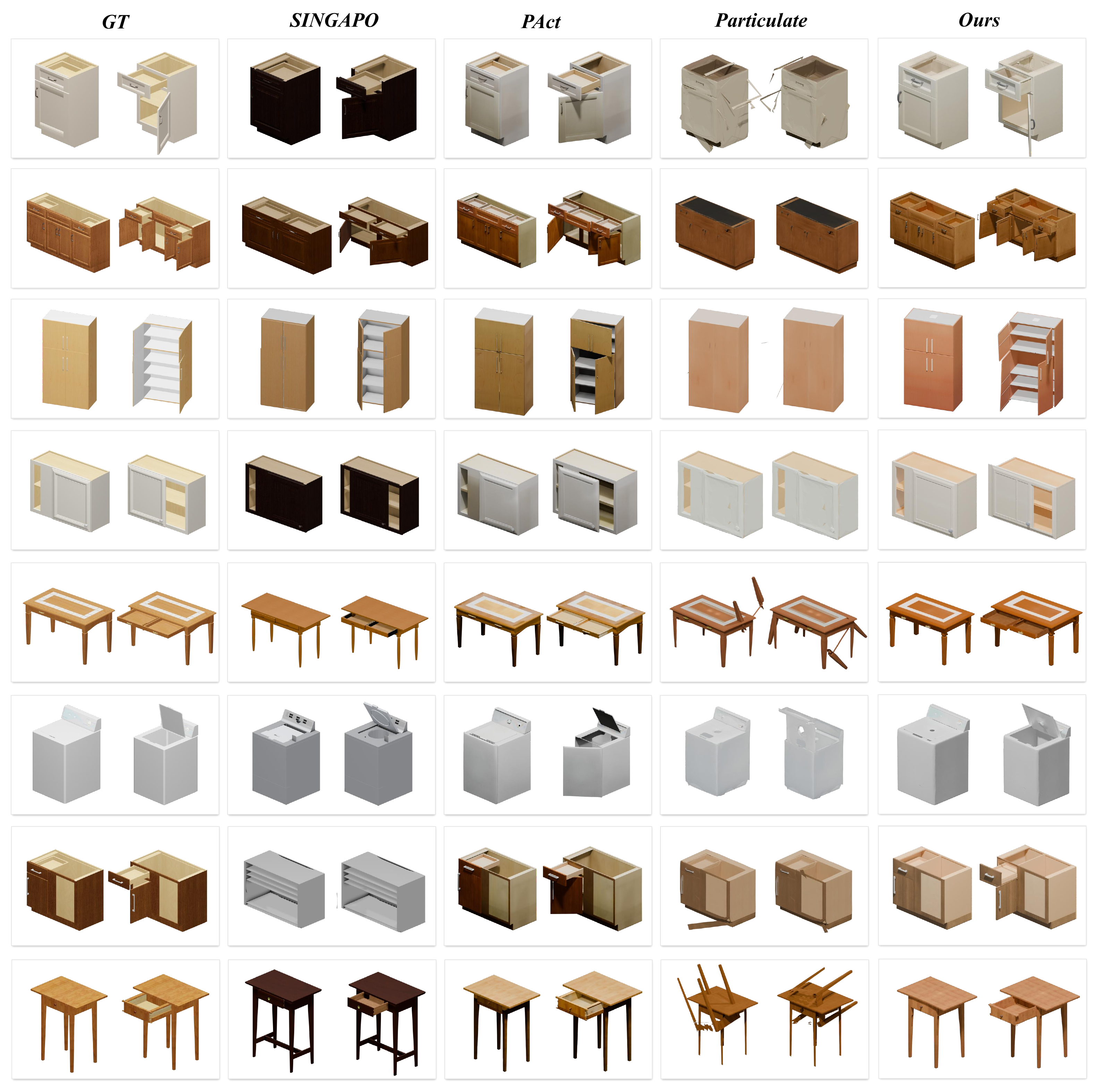}
  \caption{Qualitative comparison of articulated object reconstruction on the PartNet-Mobility dataset.}
  \label{fig:qualitative_object}
\end{figure*}

\begin{figure*}
  \includegraphics[width=\textwidth]{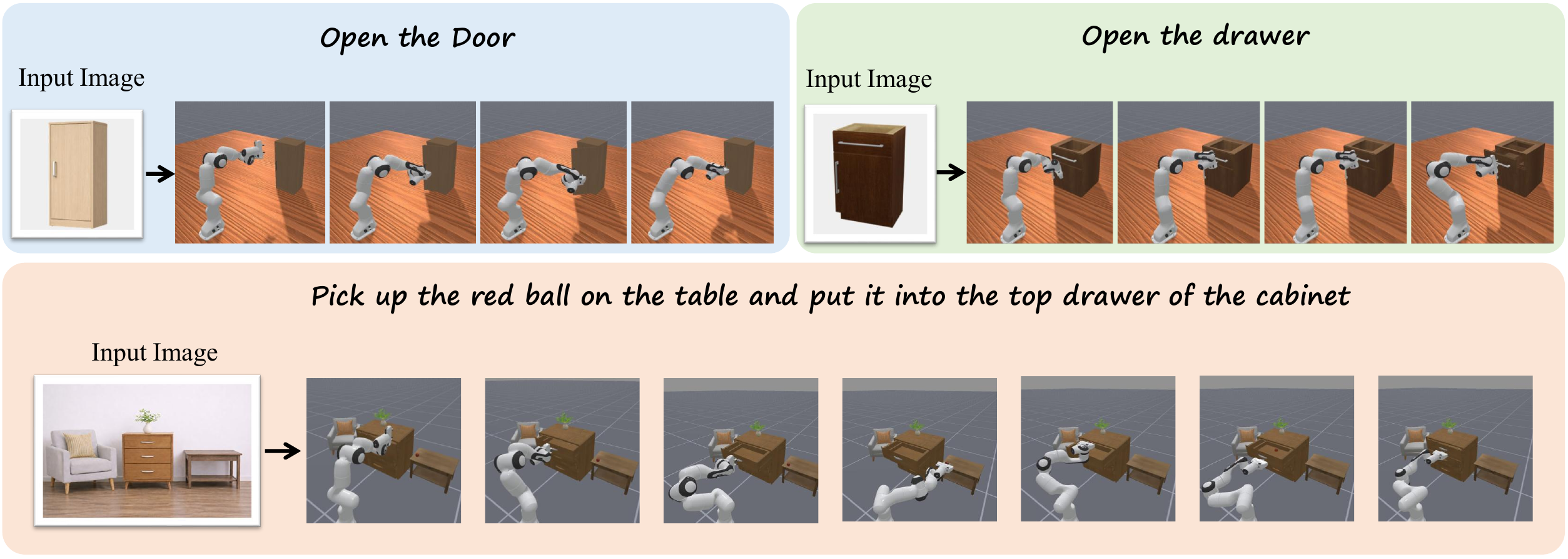}
  \caption{Embodied AI applications. We generate the corresponding interactable assets, import them into the simulator, and use them for robot simulation.}
  \label{fig:embodied_demo}
\end{figure*}

\subsection{Interactive Scene Reconstruction}

\paragraph{Datasets and Baselines.}
For scene-level evaluation, we use scene data generated by SceneSmith~\cite{scenesmith2026}, which provides detailed articulation annotations at the scene level. 
We compare our method with representative baselines from three categories.
First, we consider static scene reconstruction methods, represented by \textit{SAM 3D}~\cite{chen2025sam}, which reconstructs scene geometry and layout but does not explicitly model articulation.
Second, we compare with articulated scene reconstruction methods that rely on dense inputs, represented by \textit{DRAWER}~\cite{xia2025drawer}.
To adapt DRAWER to the single-image setting, we use the scene geometry generated by SAM 3D as its reconstructed scene geometry.
Third, we evaluate straightforward adaptations of articulated object reconstruction methods to the scene setting, including \textit{SAM 3D + Particulate}~\cite{li2025particulate}, \textit{PAct + FoundationPose}~\cite{foundationposewen2024}, and \textit{GAE (Ours) + FoundationPose}. Specifically, \textit{SAM 3D + Particulate} first reconstructs the scene geometry with SAM 3D, and then performs part segmentation and joint estimation on the reconstructed geometry. \textit{PAct + FoundationPose} and \textit{Ours + FoundationPose} augment object-level articulated reconstruction methods with an additional pose estimation module for scene composition.
Since FoundationPose requires depth maps in addition to RGB images, we estimate depth maps using Depth Anything 3~\cite{depthanything3}.

\paragraph{Results.}
Table~\ref{tab:scene_quan} and Fig.~\ref{fig:qualitative_scene} present the quantitative and qualitative results on interactive scene reconstruction. 
(1) Our method achieves the best scene interactability accuracy.
As shown, our method performs best on AS-IoU, AS-CD, and AS-PSNR. Although it ranks third on AS-CLIP, this may be because CLIP-based metrics are biased toward high-level semantics and are less sensitive to inaccuracies in articulation motion. Overall, these results demonstrate the strong capability of our method in recovering scene interactability.
(2) Our method performs well in static reconstruction, even outperforming the baseline.
This indicates that our method seamlessly incorporates interaction modeling without compromising scene reconstruction quality. Notably, our method substantially outperforms the baseline on RS-CD, which may be attributed to its ability to complete plausible internal structures of articulated objects. In contrast, simply coupling articulated object reconstruction with FoundationPose, a widely adopted pose estimation method, leads to larger errors, highlighting the susceptibility of decoupled pipelines to pose misalignment and error accumulation.
(3) Our method achieves the best usability for interactable objects.
Our method attains the highest usability rate, achieving 80\% under the loose criterion and 70\% under the medium criterion. In comparison, \textit{PAct + FoundationPose} achieves only 45.45\%, while \textit{DRAWER} obtains 0\% even under the loose criterion.
(4) To further validate the effectiveness of our method in real-world scenarios, we also test it on real-world images.
As shown in Fig.~\ref{fig:scene_demo}, our method faithfully reconstructs the scene while accurately recovering the articulated structures.

\subsection{Articulated Object Reconstruction}
\label{sec:object_exp}

\paragraph{Datasets and Baselines.} We use the test set of \textit{PartNet-Mobility} containing 75 objects for object-level evaluation. We compare our methods with 7 state-of-the-art articulated object reconstruction methods including \textit{Articulate Anything}~\cite{le2024articulate}, \textit{SINGAPO}~\cite{liusingapo}, \textit{DIPO}~\cite{wudipo}, \textit{PhysX-3D}~\cite{cao2026physx3d}, \textit{PhysX-Anything}~\cite{cao2026physx}, \textit{Particulate}~\cite{li2025particulate}, and \textit{PAct}~\cite{liu2026pact}.

\paragraph{Metrics.}
For articulated object reconstruction, we evaluate geometry, articulation consistency, and appearance quality. 
For geometry, we report three part-level errors: \textbf{$d_{\text{gIoU}}$}~$\downarrow$, defined as $1-\mathrm{gIoU}$; \textbf{$d_{\text{cDist}}$}~$\downarrow$, the centroid distance between matched parts; and \textbf{$d_{\text{CD}}$}~$\downarrow$, the Chamfer Distance between matched parts. 
Each metric is evaluated under two settings: the canonical rest state, denoted by the prefix \textbf{RS-}, and the average over all articulated states, denoted by the prefix \textbf{AS-}. 
Finally, to assess appearance quality, we report \textbf{O-CLIP}~$\uparrow$, the average CLIP similarity over rendered images from all articulation states, and \textbf{O-PSNR}~$\uparrow$, the average PSNR over rendered images from all articulation states.

\paragraph{Comparison with Baselines.}
Table~\ref{tab:object} reports the quantitative comparison with baselines, while Fig.~\ref{fig:qualitative_object} provides qualitative results.
Overall, our method achieves the best performance, ranking within the top two across all metrics.
Compared with part-retrieval-based methods represented by SINGAPO, our method reconstructs articulated objects with more faithful geometry and appearance, leading to substantial improvements.
For \textit{Particulate}, which segments an existing mesh into articulated parts, the performance is less competitive than expected.
This is mainly because AI-generated meshes often lack realistic internal structures, making them difficult to decompose into meaningful articulated components.
Compared with the single-image reconstruction baseline PAct, our method is slightly less competitive on static reconstruction metrics, but achieves better results on articulated-state geometry and visual quality.
As shown in the qualitative results, although PAct can recover plausible object geometry, its part segmentation and articulation estimation may still be sometimes inaccurate.
These improvements in articulation estimation are mainly attributed to our Generative Articulation Estimation, which effectively leverages dual-state motion cues and 3D priors for more reliable articulation estimation.

\paragraph{Ablation Studies.}
To evaluate the contribution of each design component, we conduct ablation studies, as reported in Table~\ref{tab:ablation}.
The full method achieves the best overall performance, outperforming all variants with individual components removed.
Removing voxel inner-structure augmentation leads to degraded results, demonstrating its importance for handling imperfect AI-generated voxels with unrealistic internal structures.
Without the unified cross-state attention between two-state voxels, the two articulation states are generated independently.
As a result, although the rest-state geometry remains relatively reasonable, the articulated-state metrics drop substantially, indicating that cross-state attention is crucial for maintaining shape consistency and plausible motion between the two states.
Moreover, removing the reference object voxel, the second-state image, or the segmentation mask also causes performance degradation to different extents.
This shows that these conditions provide complementary cues for dual-state generation.

\subsection{Downstream Embodied Applications}

Beyond reconstruction quality, we further evaluate the usefulness of our method in downstream embodied applications.
We first validate the usability of the generated articulated objects.
Specifically, we consider two manipulation tasks: pulling out a drawer and opening a cabinet door.
For each task, we generate the corresponding articulated assets, import them into the simulator, and use them for data collection and robot policy training.
As shown in Fig.~\ref{fig:embodied_demo}, the imported assets can successfully support the full pipeline from data collection to training and evaluation.
The trained policies achieve a \textbf{93\%} success rate during testing.

We further evaluate the usability of our generated interactive scenes.
We consider a long-horizon manipulation task in which the robot places a red ball on the table into the top drawer of a cabinet.
Due to the difficulty of training policies for such long-horizon tasks, we focus on data collection in this setting.
As shown, our generated scene enables successful collection of a scene-level long-horizon manipulation trajectory.
This result suggests that our method has strong potential for collecting robotic interaction data in complex articulated scenes.

\section{Conclusion}
While single-image 3D reconstruction has achieved significant success in recovering geometry and appearance, it remains insufficient for physical and semantic interactivity. 
To bridge this gap, we introduced the task of Single-Image 3D Interactive Scene Reconstruction, aiming to synthesize fine-grained articulated structures and holistic scene layouts from highly limited observations (i.e., single image). Our proposed RISE framework successfully transforms the traditional coarse-to-fine scene reconstruction pipeline into an interactive-oriented paradigm. Moreover, we established comprehensive evaluation metrics for validating interactive property recovery. 
Experimental results demonstrate that RISE generates high-quality, simulation-ready scenes, while downstream robotics validations confirm its potential to expand the data scaling capacity for embodied AI significantly. Future work will focus on extending this framework to monocular video to achieve more stable and efficient reconstruction outputs for complex dynamic environments.

\bibliographystyle{ACM-Reference-Format}
\bibliography{sample-base}

\appendix

\counterwithin{figure}{section}
\counterwithin{table}{section}

\renewcommand{\thefigure}{\thesection\arabic{figure}}
\renewcommand{\thetable}{\thesection\arabic{table}}


\clearpage

\section{Additional Implementation Details}

\subsection{Input Preprocessing}

\subsubsection{Object Mask Extraction.}
Following the setting of SAM 3D \cite{chen2025sam}, we manually provide interactive prompts to SAM~\cite{kirillov2023segment} for object segmentation. Specifically, for each target object in the input scene image, we use a combination of bounding-box prompts and positive/negative point prompts to specify the object of interest and refine its segmentation mask. Based on the resulting object mask, we crop the corresponding object region from the input image to obtain the object-level image used by the subsequent preprocessing modules.


\subsubsection{Articulability Prediction.}
For each cropped object, we employ Gemini 3.1 Pro Preview to determine whether it contains articulated components. Specifically, the VLM classifies each object as either articulated or non-articulated based on the presence of movable functional parts, such as doors, drawers, or other components connected through revolute or prismatic joints. This prediction determines whether the object undergoes the subsequent articulation-specific preprocessing, including second-state image generation and part segmentation map generation, as well as the downstream Generative Articulation Estimation module. The complete prompt used for articulability prediction is provided below:

\begin{lstlisting}[
    style=prompt,
    % caption={Prompt for articulability prediction.},
    label={lst:articulability_prompt}
]
You are given one image of a single object on a clean background.

Decide whether the object has at least one OBVIOUS large articulated movable part that should support a second-state generation and part segmentation step.

Count as TRUE only when the object clearly has a meaningful movable part such as:
- door
- drawer
- lid
- flap
- fold-out panel

Count as FALSE when:
- the object is static
- the object has no clear articulated open/close or pull/push structure
- it only has tiny controls like buttons, tiny knobs, switches, or decorations

Be careful about false negatives: if the image is ambiguous or you are unsure, prefer TRUE.

Return ONLY JSON in this exact schema:
{"has_movable_parts": true, "reason": "short reason"}
\end{lstlisting}



\subsubsection{Occlusion Completion}
The cropped object images may be partially occluded by surrounding objects in the scene, causing some object parts to be missing or only partially visible. 
To alleviate this issue, we use Nano-Banana 2 to complete the occluded regions of objects. 
The model is prompted to minimally complete only the occluded regions while preserving the visible object structure, appearance, and viewpoint.
This step provides a more complete object observation for subsequent preprocessing and reconstruction. The exact prompt used for occlusion completion is provided below:

\begin{lstlisting}[
    style=prompt,
    % caption={Prompt for occlusion completion.},
    label={lst:occlusion_completion_prompt}
]
The object in this image may be partially occluded (or it may not be). If there is occlusion, please complete the occluded part with MINIMAL completion. If there is no occlusion, please return the original image directly.

CRITICAL CONSTRAINTS:
- Complete ONLY the missing/occluded parts, do not modify existing parts
- DO NOT create new articulated parts, hinges, or mechanisms
- DO NOT add new objects or decorations
- The completion should be as simple as possible - just fill the gap
- Maintain the original style and material of the object
- Use a PURE WHITE background (RGB 255,255,255)
- Do not change the viewpoint or camera angle
\end{lstlisting}

\subsubsection{Second-State Image Generation}
Based on the completed object image, we use Nano-Banana 2 to generate a second articulation-state image for articulated objects. The model is instructed to preserve the object appearance, viewpoint, lighting, and static parts, while modifying only the configuration of the detected movable parts to produce a distinct articulation state. This generated image provides complementary motion and structural cues that are difficult to infer from a single observed state alone. Together with the reference image, it forms the dual-state image pair $\{I_1, I_2\}$. The exact prompt used for second-state image generation is provided below:


\begin{lstlisting}[
    style=prompt,
    % caption={Prompt for second-state generation.},
    label={lst:second_state_generation_prompt}
]
The image contains an articulated object with movable parts. 

Your task is to analyze the current state of each movable part and generate the SECOND STATE:
- If a part is currently CLOSED, OPEN it
- If a part is currently OPEN, CLOSE it
- If a part is a handle/knob without open/close concept, rotate it to a different position
- If a part is already in a middle position, move it to the opposite extreme

OPEN/CLOSE RULES:
- For rotational hinges (doors, lids): when opening, open to approximately 90-100 degrees, NOT 180 degrees
- For sliding parts such as drawers: when opening from a closed state, pull them FULLY OPEN to a clear end state, not just slightly open
- For sliding parts such as drawers: when closing, push them fully back to the closed state

CRITICAL CONSTRAINTS:
- Make MINIMAL changes - only move the detected movable parts
- DO NOT create new articulated parts or mechanisms
- DO NOT add new objects, decorations, or interior details
- When opening: show simple EMPTY interior only
- DO NOT reveal nested structures (e.g., don't create new drawers inside cabinets)
- Keep the same camera viewpoint and lighting
- Background must be PURE WHITE (RGB 255,255,255)
- Do not use transparent or checkered background
\end{lstlisting}

\subsubsection{Part Segmentation Map Generation}
For each object classified as articulated, we first generate a part-level RGB segmentation image using Nano-Banana 2. The input is the inpainted object image in the initial state. The model is instructed to segment the object based on articulated motion units, assigning each significantly movable articulated part a distinct color, while grouping small attached components with the part they belong to. Different movable parts must use different colors, and the non-movable base structure is treated as one single part with its own color. The generated image is required to be a flat-color segmentation map with a pure black background, containing only solid-colored regions without shading, texture, lighting, outlines, or realistic rendering effects.

\begin{lstlisting}[
    style=prompt,
    % caption={Prompt for part-level RGB segmentation generation.},
    label={lst:part_segmentation_prompt}
]
This is an image of an articulated object that may contain prismatic joints (e.g., drawers) or revolute joints (e.g., doors). Generate a pure segmentation map of the object.

The output must be a flat-color semantic segmentation image, not a realistic rendering. Each segmented region must be filled with a single solid color.

IMPORTANT: The background must be PURE BLACK (RGB 0,0,0). Do not use transparent, checkered, or any other background pattern. Use solid black for background.

Segment the object based on articulated motion units. Each movable articulated part should be treated as one complete part, even if it contains multiple visual regions or geometric details.

CRITICAL: Only segment parts that undergo SIGNIFICANT translational or rotational movement. Small components like buttons, small knobs, bottle caps, or tiny switches should NOT be treated as separate articulated parts. These small elements should be grouped with the base structure or the part they attach to. Only large parts with obvious motion (doors, drawers, large lids, major panels) should be segmented as separate movable parts.

Do not split a movable part into smaller regions.
All components that move together as one unit must be merged into a single segment.

Small attached components such as handles, knobs, hinges, or decorative elements must be grouped with the movable part they belong to, and should share the same color.

Different movable parts must use different colors, and colors must not be reused between different parts.

The non-movable base structure of the object should be treated as one single part and assigned its own color.

The final segmentation image must contain only flat solid color regions, with no shading, no texture, no lighting, no outlines, and no realistic object appearance.
\end{lstlisting}

The generated RGB segmentation image is then analyzed by the vision-language model Gemini 3.1 Pro Preview to estimate the number of semantic regions. The model is instructed to count the distinct color regions while ignoring small spurious regions that are likely caused by segmentation noise.

\begin{lstlisting}[
    style=prompt,
    % caption={Prompt for estimating the number of segmentation regions.},
    label={lst:segmentation_region_count_prompt}
]
This is a semantic segmentation map of an articulated object. The image uses different colors to represent different parts of the object. Black (RGB 0,0,0) represents the background. Other colors represent different movable or static parts.

Please analyze this segmentation map and count:
1. How many different colored regions are there (excluding pure black background)?
2. Each distinct color represents one part

Return ONLY a single integer number representing the total count of parts (including background).
For example, if you see:
- Black background
- Red part (door)
- Blue part (drawer)
Then return: 3

Be precise and count carefully. Do not include very small noise regions.
\end{lstlisting}

The RGB segmentation image is then converted into a discrete label map. Let $S\in\mathbb{R}^{H\times W\times 3}$ denote the generated RGB segmentation image. To reduce minor color variations introduced by the image generator, each RGB channel is quantized using a bin size of 32:
\begin{equation*}
Q(c)=32\left\lfloor \frac{c}{32}\right\rfloor+16,
\end{equation*}
where $c\in[0,255]$ is an RGB channel value. The quantized pixels are grouped according to their RGB values, and colors whose Euclidean distance in RGB space is smaller than 32 are merged. When multiple colors are merged, their representative color is computed using a pixel-count-weighted average.


The most frequent color is selected as the background color unless an explicit background color is provided, and all remaining colors are treated as foreground candidates. The estimated number of semantic regions is used to determine how many representative foreground colors should be retained. These representatives are selected iteratively by considering both the pixel area of each candidate color and its color distance from the background and the representatives already selected. To suppress small spurious regions, candidate colors are discarded, when sufficient alternatives remain, if they contain fewer than 20 pixels or account for less than 0.2\% of all foreground pixels. Each quantized pixel is then assigned to its nearest representative foreground color. Pixels are instead assigned to the background label $0$ if they exactly match the background color, or if their color distance to the background is no greater than 20 and is smaller than the distance to any foreground representative. The remaining pixels are assigned consecutive foreground labels $1,\ldots,K$, where $K$ denotes the number of foreground semantic parts. The resulting discrete label map is stored as an 8-bit single-channel image and used as the part segmentation mask $M$.



\subsubsection{VLM-Based Fallback Mechanism.}
To improve the robustness of the preprocessing pipeline, we introduce a VLM-based fallback mechanism for both RGB part-segmentation generation and second-state image generation. Specifically, we use Gemini 3.1 Pro Preview as the VLM, which serves as a visual critic to detect structurally invalid or inconsistent outputs. For a generated RGB segmentation image $S$, the VLM uses the original object image $I_1$ as a visual reference to assess whether the segmentation is correct and consistent with the input object. The detailed evaluation prompt is provided below:

\begin{lstlisting}[
    style=prompt,
    % caption={Prompt for evaluating the generated RGB segmentation image.},
    label={lst:rgb_segmentation_quality_prompt}
]
You are evaluating an RGB part-level segmentation image of an articulated object.

You are given:
1. The original object image.
2. The generated RGB segmentation image.

Evaluate whether the segmentation:

- covers the complete object with consistent boundaries;
- includes all major articulated parts, such as doors, drawers, lids, and movable panels;
- represents each functional motion unit as one region;
- groups small attached components, such as handles and hinges, with their corresponding part;
- uses distinct solid colors for different parts and pure black for the background;
- contains no hallucinated parts, missing regions, shading, texture, lighting, or realistic rendering artifacts.

Assign a score from 0 to 100. Return PASSED only if the score is at least 70 and there are no major structural errors.

Respond in exactly this format:

PASSED or FAILED
SCORE: [integer from 0 to 100]
FEEDBACK: [specific problems and suggestions, or "Good quality" if valid]
\end{lstlisting}

The VLM returns a validity decision, a quality score, and textual feedback. A candidate is accepted only when it is marked as \texttt{PASSED}, which requires a score of at least 70 and the absence of major structural errors. Otherwise, the returned feedback is appended to the segmentation-generation prompt to guide the next generation attempt: \begin{equation} S = \mathcal{G}_{\mathrm{seg}} \left( I_1, \operatorname{Feedback} \right), \end{equation} where $\mathcal{G}_{\mathrm{seg}}$ denotes the RGB segmentation generation model. Once an acceptable RGB segmentation image is obtained, it is converted into the discrete part-label map $M$ using the color quantization procedure described previously. 
The same VLM-based feedback strategy is applied to the generated second-state image. For a candidate image $I_2$, the VLM receives the original state image $I_1$, the segmentation reference, and the generated second-state image.

\begin{lstlisting}[
    style=prompt,
    % caption={Prompt for evaluating the generated second-state image.},
    label={lst:second_state_quality_prompt}
]
I need you to evaluate the quality of a generated 'second state' image for an articulated object.

You are given THREE images:
1. Image 1 (state0): The original image of the object in its initial state
2. Image 2 (segmentation): The segmentation showing different movable parts (different colors = different parts)
3. Image 3 (state1): The generated second state image

Your task is to compare state0 and state1, using the segmentation as reference, and evaluate:

QUALITY CRITERIA:
1. PART MOVEMENT (30 points): Did the movable parts actually move according to segmentation?
   - Closed parts should be opened (~90 degrees for doors/lids, pulled out for drawers)
   - Open parts should be closed
   - Parts should move in a physically correct way

2. PART PRESERVATION (25 points): Are all parts from state0 preserved in state1?
   - No parts should be deleted
   - No new parts should be created
   - Part shapes should be consistent

3. BACKGROUND CONSISTENCY (20 points): Is the background correct?
   - Should be PURE WHITE (RGB 255,255,255)
   - No new objects added
   - Camera viewpoint unchanged

4. REALISM (15 points): Does state1 look realistic?
   - Lighting consistent with state0
   - Texture/materials preserved
   - No artifacts or distortions

5. STATE CORRECTNESS (10 points): Is the state transition logical?
   - Open <-> Close should be opposite states
   - 90-degree rotation for doors (not 180)
   - Drawers pulled out (not completely removed)

OUTPUT FORMAT:
First line: PASSED or FAILED (PASSED if total score >= 70)
Second line: Total score (0-100)
Third line and beyond: Detailed feedback explaining issues found and how to fix them

Be strict but fair. Only give PASSED if the image truly follows the segmentation boundaries and correctly transforms the object state.
\end{lstlisting}

The VLM evaluates the generated second-state image by comparing it with the initial-state image, using the segmentation map as a reference for movable parts. A candidate is marked as \texttt{PASSED} if its total score reaches 70 or higher. Otherwise, the returned feedback is incorporated into the next generation prompt:
\begin{equation*}
    I_2 = \mathcal{G}_{\mathrm{state}}\left(I_1, M, \operatorname{Feedback}\right)
\end{equation*}
where $\mathcal{G}_{\mathrm{state}}$ denotes the second-state generation model. The feedback loop is executed for a fixed maximum number of attempts. If no candidate passes the quality threshold, the candidate with the highest VLM score is selected as the final result.

\subsection{Joint Estimation}

After obtaining the voxel representations of an object part in two states, we convert each voxel grid into a point cloud by treating the center of every occupied voxel as a 3D point. Let $\mathcal{P}_0$ and $\mathcal{P}_1$ denote the resulting point clouds for the two states, respectively. We estimate the joint type and its motion parameters by comparing their geometric alignment under candidate prismatic and revolute transformations. 
We first define the symmetric nearest-neighbor Chamfer distance between two point clouds as
\begin{equation*}
D_{\mathrm{ch}}(\mathcal{A},\mathcal{B}) =
\frac{1}{|\mathcal{A}|}\sum_{\mathbf{a}\in\mathcal{A}}
\min_{\mathbf{b}\in\mathcal{B}}\|\mathbf{a}-\mathbf{b}\|_2
+
\frac{1}{|\mathcal{B}|}\sum_{\mathbf{b}\in\mathcal{B}}
\min_{\mathbf{a}\in\mathcal{A}}\|\mathbf{b}-\mathbf{a}\|_2 .
\end{equation*}
The distance between the untransformed source and target point clouds
$e_0=D_{\mathrm{ch}}(\mathcal{P}_0,\mathcal{P}_1)$
is used as the baseline error.

For a prismatic joint, the transformation is parameterized by a translation vector $\mathbf{t}\in\mathbb{R}^3$:
\begin{equation*}
T_{\mathrm{pris}}(\mathbf{x};\mathbf{t})=\mathbf{x}+\mathbf{t}.
\end{equation*}
We first generate coarse translation hypotheses by randomly selecting one source point and one target point and setting their difference as the candidate translation. At most $800$ hypotheses are sampled, with the actual number limited to $2|\mathcal{P}_0|$. 
The candidate with the lowest symmetric Chamfer distance is used to initialize a nonlinear least-squares refinement. Starting from this initialization, we further optimize the translation parameters by minimizing the bidirectional nearest-neighbor residuals between the transformed source point cloud and the target point cloud. The optimization is terminated upon convergence or after at most 200 objective-function evaluations.
The refined translation is accepted only if it improves the coarse candidate; otherwise, the original coarse candidate is retained. The translation magnitude is denoted by $d_{\mathrm{pris}}=\|\mathbf{t}\|_2$.

For a revolute joint, we assume pure rotation without an additional translation. The transformation is parameterized by an axis direction $\mathbf{u}$, a pivot point $\mathbf{p}$, and an angle $\theta$:
\begin{equation*}
T_{\mathrm{rev}}(\mathbf{x};\mathbf{u},\mathbf{p},\theta)
=
\mathbf{R}(\theta\mathbf{u})(\mathbf{x}-\mathbf{p})+\mathbf{p},
\end{equation*}
where $\mathbf{u}$ is normalized and $\mathbf{R}(\theta\mathbf{u})$ is the corresponding axis-angle rotation matrix. 
To estimate the pivot location, we first identify a putative hinge-contact region from the two point clouds. For a revolute joint, points close to the hinge undergo relatively small spatial displacement between articulation states and therefore tend to remain close to the corresponding geometry in the other state. Based on this observation, we compute the nearest-neighbor distance from each point to the other-state point cloud and select the points with the smallest distances from both states. For each state, we select $5\%$ of the points, with the number of selected points clipped to the range $[20,64]$. The union of the selected points forms the contact set $\mathcal{C}$, whose centroid is used as the initial contact center $\mathbf{c}_{\mathcal{C}}$ for subsequent pivot estimation.

We generate candidate rotation axes from the principal directions of both the contact region and the full source point cloud, using the three eigenvectors of each covariance matrix together with the three world coordinate axes. Candidate directions with an absolute pairwise dot product above $0.98$ are treated as duplicates and removed, since opposite directions represent the same geometric axis. For each remaining candidate, we use $\mathbf{c}_{\mathcal{C}}$ as the initial pivot and compute the median distance from the contact points to the axis. Candidates with a median distance below $2.5$ voxel units are retained. If none passes this filter, all non-duplicate candidates are kept to avoid prematurely rejecting the revolute hypothesis.

For each feasible axis direction $\mathbf{u}$, we evaluate $120$ uniformly spaced candidate angles over $[-\pi,\pi)$. The angle that yields the lowest symmetric Chamfer distance between the transformed source point cloud and the target point cloud is selected as the initial angle. We then jointly refine the rotation angle $\theta$ and pivot point $\mathbf{p}$ by minimizing the following objective:
\begin{equation*}
\mathcal{L}_{\mathrm{rev}}(\theta,\mathbf{p};\mathbf{u})
=
\mathcal{L}_{\mathrm{NN}}
+
8^2\mathcal{L}_{\mathrm{axis}}
+
15^2\mathcal{L}_{\mathrm{pivot}},
\end{equation*}
where
\begin{equation*}
\begin{aligned}
\mathcal{L}_{\mathrm{NN}}
&=
\sum_{\mathbf{x}\in T_{\mathrm{rev}}(\mathcal{P}_0)}
\min_{\mathbf{y}\in\mathcal{P}_1}
\|\mathbf{x}-\mathbf{y}\|_2^2
+
\sum_{\mathbf{y}\in\mathcal{P}_1}
\min_{\mathbf{x}\in T_{\mathrm{rev}}(\mathcal{P}_0)}
\|\mathbf{y}-\mathbf{x}\|_2^2,\\
\mathcal{L}_{\mathrm{axis}}
&=
\sum_{\mathbf{c}\in\mathcal{C}}
d\!\left(\mathbf{c},
\mathrm{axis}(\mathbf{p},\mathbf{u})\right)^2,\\
\mathcal{L}_{\mathrm{pivot}}
&=
\|\mathbf{p}-\mathbf{c}_{\mathcal{C}}\|_2^2.
\end{aligned}
\end{equation*}
Here, $T_{\mathrm{rev}}(\mathcal{P}_0)$ denotes the source point cloud transformed by rotation around the candidate axis, $\mathcal{C}$ is the estimated contact region, and $\mathbf{c}_{\mathcal{C}}$ is its centroid. The first term encourages the transformed source point cloud to align with the target point cloud in both directions. The second term encourages the contact region to remain close to the estimated rotation axis, while the third term regularizes the pivot toward the contact-region centroid. The weights $8$ and $15$ are implemented as residual weights in the least-squares formulation and therefore appear squared in the corresponding objective. The optimization is terminated upon convergence or after at most $1200$ objective-function evaluations. Among all feasible axis candidates, we select the solution with the lowest final symmetric Chamfer distance. Finally, the fitted angle is represented by an equivalent angle in the principal range $[-\pi,\pi]$.

The joint type is determined from the relative improvements of the prismatic and revolute fits:
\begin{equation*}
\Delta_{\mathrm{pris}}=\frac{e_0-e_{\mathrm{pris}}}{e_0+10^{-12}},
\qquad
\Delta_{\mathrm{rev}}=\frac{e_0-e_{\mathrm{rev}}}{e_0+10^{-12}},
\end{equation*}
where $e_{\mathrm{pris}}$ and $e_{\mathrm{rev}}$ are the final Chamfer errors of the two hypotheses. If both relative improvements are smaller than $0.05$, the part is classified as fixed. Otherwise, the part is classified as revolute when
\begin{equation*}
\Delta_{\mathrm{rev}}>\Delta_{\mathrm{pris}}+0.02
\quad\text{and}\quad
|\theta|>8^{\circ}.
\end{equation*}
If this condition is not satisfied, the translation magnitude is used as a final discriminator: the part is classified as fixed when $\|\mathbf{t}\|_2<0.5$ voxel units and as prismatic otherwise. Therefore, the implementation does not use an absolute Chamfer-distance threshold for joint classification; instead, it combines relative fitting improvement with explicit translation and rotation thresholds.

For prismatic joints, the motion range is reported as $[0,|\mathbf{t}|_2/64]$, where $64$ denotes the voxel resolution along each spatial dimension. The axis origin is computed as $\overline{\mathbf{x}}_0/64-0.5$, where $\overline{\mathbf{x}}_0$ is the centroid of the source point cloud. For revolute joints, the pivot is transformed in the same way as $\mathbf{p}/64-0.5$, while the axis direction is normalized and the fitted rotation angle is used as the joint range. Fixed joints are assigned a zero motion range, $[0,0]$.

\subsection{Training and Inference}

\subsubsection{Training Details}
The Dual-State Generation Model is initialized from our pretrained image-to-3D sparse voxel generation model and finetuned on articulated-object data. We use the training split of PartNet-Mobility together with the augmented data constructed by SINGAPO~\cite{liusingapo}, resulting in 3,536 training samples in total. The voxel resolution is set to $64^3$, and the maximum number of object parts is set to 12.
We optimize the model using the AdamW~\cite{loshchilov2017decoupled} optimizer with a constant learning rate of $5\times10^{-5}$, a weight decay of 0.01, and $\beta_1=0.9$, $\beta_2=0.999$. The batch size is set to 10 per GPU, resulting in an effective batch size of 80 across 8 GPUs. The model is trained for 10 epochs.
Training is performed using BF16 precision on 8 NVIDIA A800 GPUs, each with 80 GB of memory.
During training, we use a Flow Matching objective with 1,000
training timesteps. The noise levels are sampled from a logit-normal distribution with mean $0.0$ and standard deviation $1.0$, using a scheduler shift of $1.0$ without dynamic shifting. The coarse whole-object voxel frame is kept clean, while the part-level state representations are corrupted with Gaussian noise. The image and segmentation conditions are jointly dropped with probability $0.1$.

\subsubsection{Data Augmentation Details}
The coarse geometry generated by the upstream model may contain incomplete or unrealistic structures, particularly in regions that are not directly observable from a single image, leading to a domain gap between the training geometry and AI-generated coarse geometry. To improve robustness to such imperfect inputs, we apply several voxel-level augmentations to the reference coarse geometry during training. Our primary augmentation is \emph{internal-voxel dropping}, which removes voxels from internal object regions to mimic the missing or unrealistic internal structures frequently observed in generated coarse geometry. We additionally employ random voxel dropping, which removes voxels without restricting them to internal regions, and random scaling to introduce geometric variations. During training, augmented and unaugmented samples are mixed, while augmented samples are constructed from combinations of the two voxel-dropping strategies with or without random scaling. These augmentations expose the model to diverse forms of imperfect coarse geometry and improve its robustness to upstream reconstruction errors. No such augmentation is applied during inference.

\subsubsection{Inference Details}

At inference time, the model uses the two state images, the
part-level segmentation mask, and the coarse voxel geometry as
conditions. The images are jointly cropped and resized to
$518\times518$, while the segmentation mask is downsampled to
$37\times37$. The number of generated parts $K$ is determined by counting the foreground parts in the part segmentation mask and is limited by the configured maximum number of parts. For the
complete scene pipeline, we use 50 denoising steps, a guidance scale of
$6.0$, a voxel resolution of $64^3$.

\subsection{Single Articulated Object Evaluation}
The evaluation of single articulated object reconstruction uses six
normalized articulation states,
\[
\mathcal{R}=\{0,0.2,0.4,0.6,0.8,1.0\},
\]
where $0$ denotes the canonical rest state.
Before part matching, the predicted geometry at the rest state is aligned with
the ground-truth geometry using scale estimation and ICP registration. The alignment uses 5,000 sampled points. The resulting transformation is
then reused for all articulation states.

\paragraph{Part matching.}
The parts of the predicted and ground-truth objects are matched using the
Hungarian algorithm. The matching cost is the Euclidean distance between the
centers of the corresponding part bounding boxes. The matching computed at the
rest state is reused for all articulation states. Metrics are evaluated in both
prediction-to-ground-truth and ground-truth-to-prediction directions, and the
two results are averaged.

\paragraph{Geometric metrics.}
For a matched pair of parts, let $B^{gt}$ and $B^{pred}$ denote their
axis-aligned bounding boxes. Their generalized IoU is
\[
\operatorname{GIoU}
=
\operatorname{IoU}(B^{gt},B^{pred})
-
\frac{
\operatorname{Vol}(C)
-
\operatorname{Vol}(B^{gt}\cup B^{pred})
}{
\operatorname{Vol}(C)
},
\]
where $C$ is the smallest axis-aligned bounding box enclosing both parts. We
use the generalized IoU error:
\[
d_{\mathrm{gIoU}}=1-\operatorname{GIoU}.
\]
The centroid distance is defined as
\[
d_{\mathrm{cDist}}
=
\|c^{gt}-c^{pred}\|_2,
\]
where $c^{gt}$ and $c^{pred}$ are the centers of the two part bounding boxes.

For two sampled part surfaces $X^{gt}$ and $X^{pred}$, the Chamfer distance is
\begin{equation*}
\begin{aligned}
d_{\mathrm{CD}}(X^{gt},X^{pred})
=
\frac{1}{2}\Bigg(
&\frac{1}{|X^{gt}|}
\sum_{x\in X^{gt}}
\min_{y\in X^{pred}}\|x-y\|_2 \\
&+
\frac{1}{|X^{pred}|}
\sum_{y\in X^{pred}}
\min_{x\in X^{gt}}\|y-x\|_2
\Bigg).
\end{aligned}
\end{equation*}
We sample 2,048 points from each part surface for computing
$d_{\mathrm{CD}}$.

The prefix RS denotes the value at the rest state:
\[
\mathrm{RS\text{-}}d_{\mathrm{gIoU}}
=
d_{\mathrm{gIoU}}(0),
\quad
\mathrm{RS\text{-}}d_{\mathrm{cDist}}
=
d_{\mathrm{cDist}}(0),
\quad
\mathrm{RS\text{-}}d_{\mathrm{CD}}
=
d_{\mathrm{CD}}(0).
\]
The prefix AS denotes the average over all valid articulation states:
\[
\mathrm{AS\text{-}}d_m
=
\frac{1}{|\mathcal{R}|}
\sum_{r\in\mathcal{R}} d_m(r),
\qquad
m\in
\{\mathrm{gIoU},\mathrm{cDist},\mathrm{CD}\},
\]
where $\mathcal{R}$ is the set of states with valid part comparisons. All
three geometric metrics are lower-is-better.

\paragraph{Appearance metrics.}
For each articulation state, the predicted and ground-truth objects are
rendered from the same 14 viewpoints, consisting of six axis-aligned views and
eight diagonal views. The rendering resolution is $336\times336$.
Let $\phi(\cdot)$ denote the $\ell_2$-normalized feature extracted by CLIP~\cite{radford2021learning}. The object-level CLIP score is
\[
\mathrm{O\text{-}CLIP}
=
\frac{1}{|\mathcal{R}||\mathcal{V}|}
\sum_{r\in\mathcal{R}}
\sum_{v\in\mathcal{V}}
\phi(I^{gt}_{r,v})^{\mathsf T}
\phi(I^{pred}_{r,v}).
\]

For an RGB image pair with pixel range $[0,255]$, PSNR is computed as
\[
\operatorname{PSNR}(I^{gt},I^{pred})
=
10\log_{10}
\left(
\frac{255^2}
{\operatorname{MSE}(I^{gt},I^{pred})}
\right).
\]
The object-level appearance metric $\mathrm{O\text{-}PSNR}$ is the average
PSNR over all articulation states and viewpoints. Both
$\mathrm{O\text{-}CLIP}$ and $\mathrm{O\text{-}PSNR}$ are higher-is-better
metrics.

\subsection{Interactive Scene Evaluation}

The scene-level evaluation is performed after global alignment of the
predicted and ground-truth scenes. The default global alignment uses 5,000
sampled points, followed by FPFH-based RANSAC initialization and multi-stage
ICP refinement. For scene-level Chamfer distance, 8,192 points are sampled
from the complete scene surface.

\paragraph{Static reconstruction.}
For each scene object $j$, let $B_j^{gt}$ and $B_j^{pred}$ be its
ground-truth and predicted axis-aligned bounding boxes. The 3D IoU is
\[
\operatorname{IoU}_j
=
\frac{
\operatorname{Vol}(B_j^{gt}\cap B_j^{pred})
}{
\operatorname{Vol}(B_j^{gt}\cup B_j^{pred})
}.
\]
The static metric is computed at the rest state:
\[
\mathrm{RS\text{-}IoU}
=
\frac{1}{M}
\sum_{j=1}^{M}\operatorname{IoU}_j,
\]
where $M$ is the number of scene objects. If an object is missing from either
the prediction or the ground truth, its IoU is set to zero.

Let $X_0^{gt}$ and $X_0^{pred}$ denote the ground-truth and predicted
scene point clouds at the rest state. The static Chamfer metric is
\[
\mathrm{RS\text{-}CD}
=
d_{\mathrm{CD}}(X_0^{gt},X_0^{pred}).
\]
Higher $\mathrm{RS\text{-}IoU}$ and lower $\mathrm{RS\text{-}CD}$ indicate
better static reconstruction.

\paragraph{Scene interactability.}
For each state $r\in\mathcal{R}$, we generate the predicted scene by articulating each object according to its estimated joint parameters, and construct the corresponding ground-truth scene using the ground-truth articulation parameters and scene geometry. 
The geometric interactability metrics are
\[
\mathrm{AS\text{-}IoU}
=
\frac{1}{|\mathcal{R}|}
\sum_{r\in\mathcal{R}}
\left(
\frac{1}{M}
\sum_{j=1}^{M}\operatorname{IoU}_j(r)
\right),
\]
and
\[
\mathrm{AS\text{-}CD}
=
\frac{1}{|\mathcal{R}|}
\sum_{r\in\mathcal{R}}
d_{\mathrm{CD}}(X_r^{gt},X_r^{pred}).
\]

The visual metrics are computed using the same 14 viewpoints for every state:
\[
\mathrm{AS\text{-}CLIP}
=
\frac{1}{|\mathcal{R}||\mathcal{V}|}
\sum_{r\in\mathcal{R}}
\sum_{v\in\mathcal{V}}
\phi(I^{gt}_{r,v})^{\mathsf T}
\phi(I^{pred}_{r,v}),
\]
and
\[
\mathrm{AS\text{-}PSNR}
=
\frac{1}{|\mathcal{R}||\mathcal{V}|}
\sum_{r\in\mathcal{R}}
\sum_{v\in\mathcal{V}}
\operatorname{PSNR}(I^{gt}_{r,v},I^{pred}_{r,v}).
\]
The IoU, CLIP, and PSNR metrics are higher-is-better, while Chamfer distance
is lower-is-better.

\paragraph{Object usability.}
Object usability is determined directly from the single-object metrics
defined above. An articulated object is usable under criterion $k$ if all
single articulated object metrics satisfy the
corresponding thresholds:
\[
\mathrm{AS\text{-}}d_{\mathrm{gIoU}}\leq\tau_{k,g},
\qquad
\mathrm{AS\text{-}}d_{\mathrm{cDist}}\leq\tau_{k,c},
\qquad
\mathrm{AS\text{-}}d_{\mathrm{CD}}\leq\tau_{k,d},
\]
\[
\mathrm{O\text{-}CLIP}\geq\tau_{k,\mathrm{clip}},
\qquad
\mathrm{O\text{-}PSNR}\geq\tau_{k,\mathrm{psnr}}.
\]
The thresholds are listed in Table~\ref{usibility_threshold}.


\begin{table}[t]
    \centering
    \caption{Thresholds for articulated-object usability.}
    \label{usibility_threshold}
    \begin{tabular}{lccccc}
        \toprule
        Criterion & $d_{\mathrm{gIoU}}$ & $d_{\mathrm{cDist}}$ & $d_{\mathrm{CD}}$ & O-CLIP & O-PSNR \\
        \midrule
        Use-L & 0.70 & 0.12 & 0.10 & 0.85 & 16 \\
        Use-M & 0.50 & 0.08 & 0.06 & 0.88 & 18 \\
        Use-S & 0.35 & 0.05 & 0.04 & 0.90 & 20 \\
        \bottomrule
    \end{tabular}
\end{table}

Finally, the usability score is the percentage of articulated objects that
satisfy the corresponding criterion:
\[
\mathrm{Use\text{-}k}
=
\frac{1}{N_{\mathrm{art}}}
\sum_{j=1}^{N_{\mathrm{art}}}
\mathbb{I}_k(j),
\qquad
k\in\{\mathrm{L},\mathrm{M},\mathrm{S}\},
\]
where $N_{\mathrm{art}}$ is the number of articulated objects in the
ground-truth scene and $\mathbb{I}_k(j)$ equals one if object $j$ satisfies all
thresholds under criterion $k$.

\section{Robustness of Input Preprocessing}
\label{robustness_preprocessing}

To quantitatively assess the reliability of the preprocessing pipeline, we evaluate each preprocessing step on 15 sampled scenes containing 66 objects in total, including 32 static objects and 34 articulated objects. Articulability classification and inpainting are evaluated over all 66 objects. For the articulation-specific preprocessing steps, i.e., part segmentation map generation and second-state image generation, we evaluate only the articulated objects that are correctly identified, resulting in 33 evaluated objects.

Since these generation results are difficult to assess automatically, we manually assess the success of each case. Specifically, articulability classification is considered successful when the articulated/static category is correctly predicted; inpainting is successful when occluded regions are plausibly completed without altering the original object structure; part segmentation is successful when the major articulated parts are correctly and consistently separated; and second-state generation is successful when the movable parts undergo a plausible state change while preserving the object structure and appearance.

\begin{table}[t]
    \centering
    \caption{Success rates of different preprocessing steps on 15 sampled scenes containing 66 objects. Segmentation and second-state image generation are evaluated on the 33 correctly identified articulated objects.}
    \label{tab:preprocessing_success_rate}
    \resizebox{\linewidth}{!}{
    \begin{tabular}{lcccc}
        \toprule
        Step &
        Articulability classification &
        Inpainting &
        Segmentation &
        Second-state generation \\
        \midrule
        Success rate &
        98.48\% (65/66) &
        95.45\% (63/66) &
        96.97\% (32/33) &
        87.88\% (29/33) \\
        \bottomrule
    \end{tabular}}
\end{table}



As shown in Table~\ref{tab:preprocessing_success_rate}, the preprocessing pipeline achieves high success rates across all stages. Articulability classification, inpainting, and part-level segmentation reach success rates of 98.48\%, 95.45\%, and 96.97\%, respectively, indicating that these steps are generally reliable. Second-state image generation achieves a relatively lower success rate of 87.88\%, reflecting the greater difficulty of synthesizing a plausible alternative articulation state while preserving the object structure, appearance, and viewpoint. Nevertheless, the majority of articulated objects are successfully processed, providing reliable inputs for subsequent articulation estimation.

In addition, successful downstream reconstruction does not require the preprocessing results to be pixel-perfect. In our scene-level experiments, we observe that the proposed method remains tolerant to moderate imperfections in the generated segmentation maps and dual-state images. Typical deviations include minor errors around part-mask boundaries, small variations in object appearance or geometric details, and slight viewpoint differences between the two articulation states. Such imperfections may occur in practical preprocessing but can still lead to reasonable articulation reconstruction results. This observation suggests that the downstream Dual-State Generation Model can effectively utilize the generated preprocessing cues even when they contain moderate inconsistencies, rather than requiring strictly aligned or perfectly accurate intermediate results.
Overall, these results demonstrate that the preprocessing pipeline provides sufficiently reliable inputs for RISE in most cases.

\section{Limitations and Failure Analysis}

Although RISE demonstrates robust performance across diverse interactive scenes, we observe several limitations and failure cases that mainly arise from the highly under-constrained nature of single-image interactive scene reconstruction.

\begin{figure}[t]
  \includegraphics[width=\columnwidth]{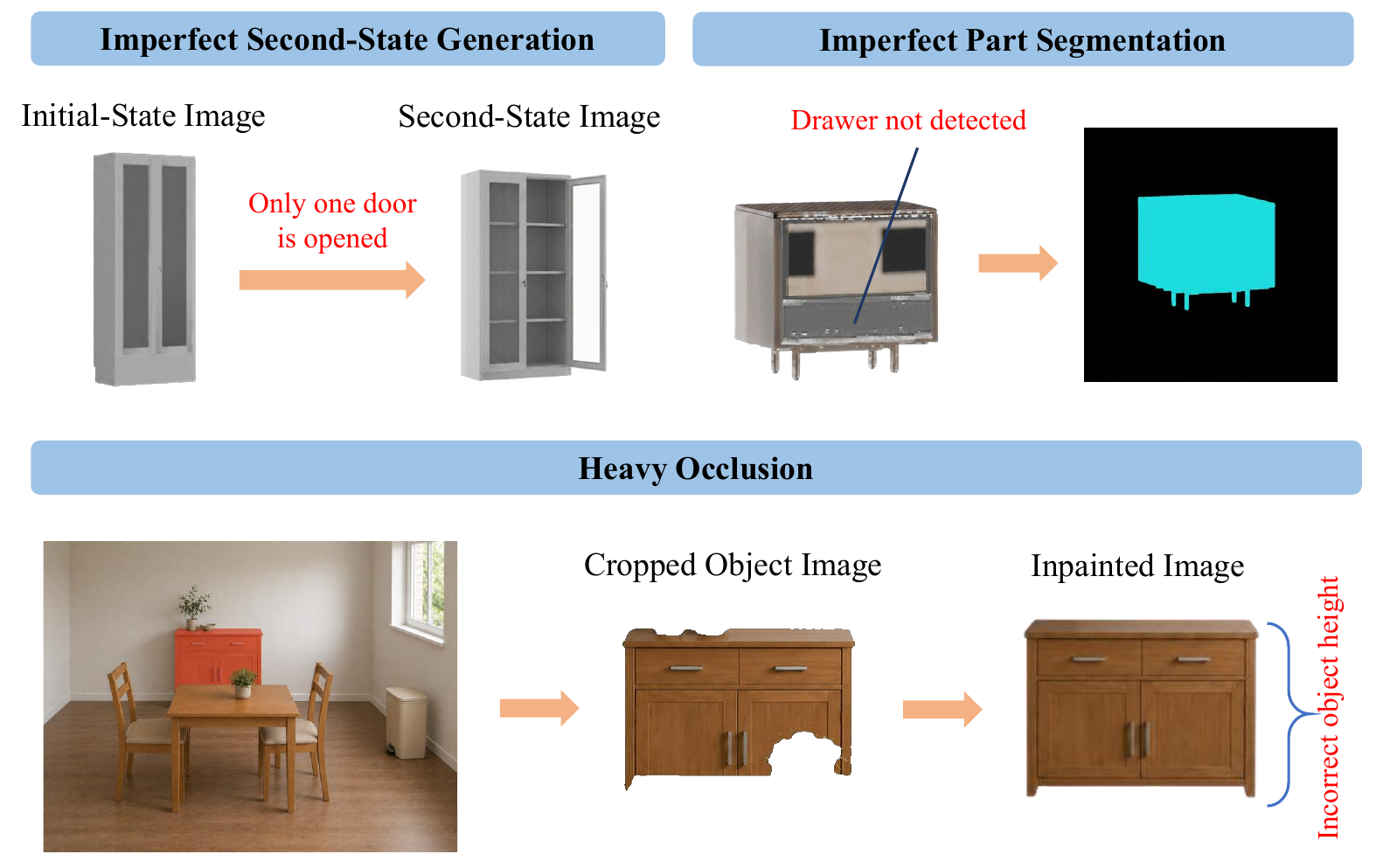}
  \caption{Representative failure cases involving inaccurate second articulation-state images, incorrect part segmentation maps, and heavy occlusion.}
  \label{fig:occlusion_fail}
\end{figure}

\paragraph{Dependence on Generated Intermediate Results and Occlusion.}
Our pipeline relies on generated intermediate results, including the second articulation-state image and part segmentation map. 
Although these intermediate results are generally reliable, Section~\ref{robustness_preprocessing} shows that occasional errors still occur, which may propagate to subsequent dual-state voxel generation and articulation estimation.
This issue can become more pronounced under severe occlusion, where limited visible evidence makes accurate inpainting challenging. As a result, the completed object image may deviate from the true appearance or structure of the object, potentially introducing errors into subsequent reconstruction and articulation estimation. 
Representative failure cases involving inaccurate second articulation-state images, incorrect part segmentation maps, and heavy occlusion are shown in Fig.~\ref{fig:occlusion_fail}.

\paragraph{Limitations in Modeling Complex Articulation Mechanisms.}
Our current articulation representation focuses on common rigid joint types, including fixed, revolute, and prismatic joints. While these joint types cover many common articulated household objects, more complex mechanisms involving coupled motion, compound joints, non-rigid deformation, or other unusual kinematic constraints are beyond the current formulation.

\paragraph{Object Pose Errors.}
The object poses predicted by the upstream SAM 3D model are not always exact. As shown in Table~\ref{tab:scene_quan}, although our method achieves the best static reconstruction performance with an RS-IoU of 0.416 and an RS-CD of 0.075, the remaining errors indicate that the reconstructed scene is still not perfectly aligned with the ground truth, partly due to inaccuracies in absolute object-pose estimation. Nevertheless, the reconstructed scenes generally preserve a reasonable overall layout. Our primary goal is to recover plausible articulated scene configurations rather than exact object poses, so moderate pose inaccuracies are acceptable as long as the overall scene arrangement remains coherent.

\begin{figure}[t]
  \includegraphics[width=\columnwidth]{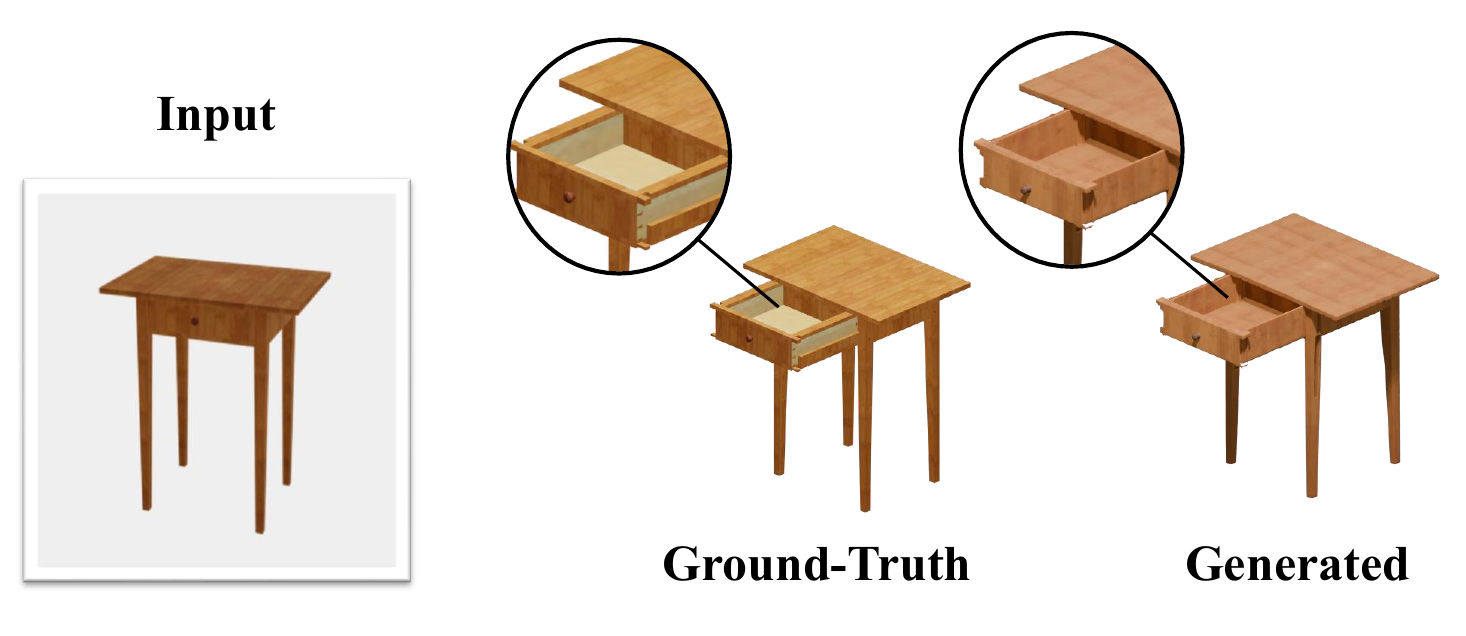}
  \caption{Texture hallucination in regions invisible in the input image. The unseen drawer interior is inferred to match the style of the visible exterior, while the ground-truth interior has a different color, resulting in a texture mismatch.}
  \label{fig:texture_fail}
\end{figure}

\paragraph{Texture Hallucination in Unseen Regions.}
Appearance reconstruction of unseen surfaces is inherently ambiguous from a single image. During geometry and texture refinement, TRELLIS.2 relies on learned priors to complete textures in regions that are not visible in the input view. Although this generally produces plausible appearance, the completed textures are not guaranteed to match the true unseen surfaces and may occasionally contain hallucinated colors, materials, or local texture patterns. As shown in Fig.~\ref{fig:texture_fail}, when the drawer interior is invisible in the input image, the model infers its texture to be stylistically consistent with the visible exterior. However, the ground-truth interior has a different color, resulting in a mismatch between the generated and ground-truth textures.

\begin{figure}[t]
  \includegraphics[width=\columnwidth]{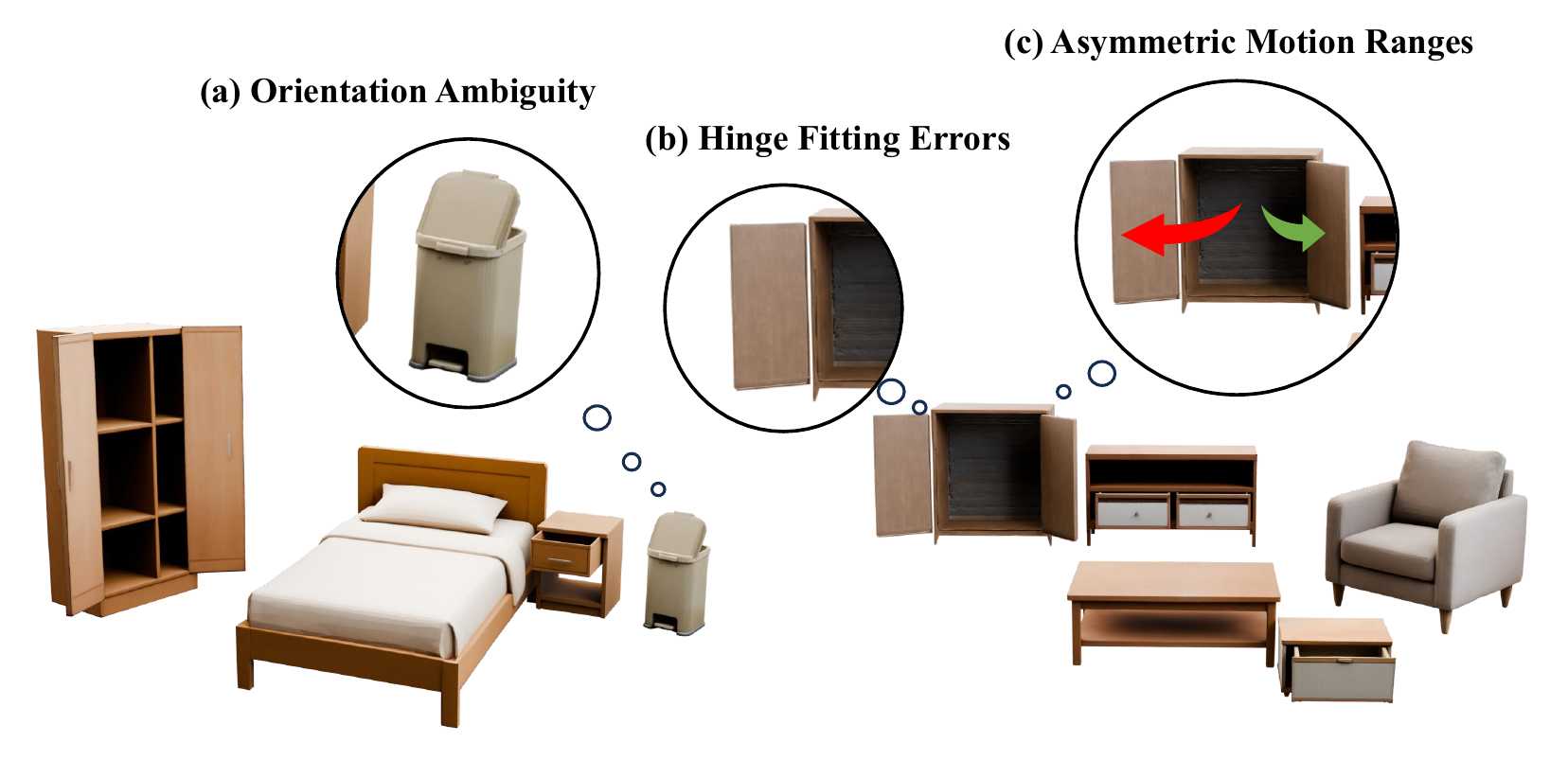}
  \caption{Representative failure cases. (a) \textbf{Orientation ambiguity:} the highly symmetric geometry of the garbage bin leads to an incorrect opening direction of the lid. (b) \textbf{Hinge fitting errors:} inaccurate hinge estimation results in loose alignment between the cabinet door and body. (c) \textbf{Asymmetric motion ranges:} two similar cabinet doors are assigned inconsistent opening ranges. Enlarged views highlight the corresponding failure cases.}
  \label{fig:failure}
\end{figure}

\paragraph{Orientation Ambiguity.}
For objects with highly symmetric geometry, the available geometric cues may be insufficient to determine the correct articulation direction. In general, asymmetric structures or local geometric cues such as handles can help resolve object orientation. However, as shown in Fig.~\ref{fig:failure} (a), such cues are weak for the highly symmetric garbage bin, leading to orientation ambiguity and an incorrect opening direction of the lid.

\paragraph{Hinge Fitting Errors.}
Errors may also arise during geometric articulation fitting. As shown in Fig.~\ref{fig:failure} (b), inaccurate hinge-parameter estimation results in imperfect alignment between the cabinet door and the cabinet body, leaving a visible gap around the hinge region.

\paragraph{Asymmetric Motion Ranges.}
As shown in Fig.~\ref{fig:failure} (c), the asymmetric door orientations are caused by inconsistent estimated motion ranges. The motion range of each articulated part is recovered independently from the geometric transformation between its two generated states. However, the generated second-state image may open two geometrically similar cabinet doors by different angles. Consequently, these asymmetric state changes lead to different recovered motion ranges, which are further reflected in the final reconstruction.

\section{Embodied AI Applications Details}

\subsection{Simulation and Robot Setup}
We conduct the downstream embodied-AI experiments in ManiSkill 3.0.0b12~\cite{tao2024maniskill3} with SAPIEN 3.0.0b1~\cite{Xiang_2020_SAPIEN} using the GPU simulation backend. The reconstructed articulated assets are exported as URDFs, where box primitives are used to approximate the collision geometry for stable contact simulation. We use a Franka Panda robot with the \texttt{pd\_joint\_pos} control mode. Each action is an 8-D vector consisting of seven arm joint-position targets and one gripper command. The open-door environment runs at a physics frequency of 100 Hz and a control frequency of 20 Hz, while the drawer environment uses the default ManiSkill simulation and control frequencies. Both environments use a fixed camera to obtain point-cloud observations, and the policy receives only the XYZ coordinates of the sampled point cloud rather than RGB images.

\subsection{Task Definition and Demonstration Collection}
We consider two object-level manipulation tasks using articulated assets reconstructed by our method: opening a cabinet door and pulling out a drawer. For the door-opening task, the task is considered successful when the door reaches at least $30\%$ of its full range. For the drawer-opening task, success is defined as pulling the drawer by at least $30\%$ of its range.

Expert demonstrations are generated using MPLib. For door opening, the robot first plans to a pre-grasp pose using RRT, approaches and grasps the handle through screw-based motion planning, and then follows the handle trajectory induced by the revolute joint. For drawer opening, the robot similarly plans to the handle, grasps it, and pulls the drawer along the opening direction. The demonstrations are stored using the 8-D joint-position action representation. Point-cloud observations are obtained from the depth camera and downsampled to 512 points using farthest-point sampling. During policy training and evaluation, only the XYZ coordinates are used.

\subsection{Policy Architecture and Training}
We train a 3D diffusion policy~\cite{ze20243d} using point-cloud and robot-state observations. At each decision step, the policy takes the two most recent observations as input. Each $512\times3$ point cloud is encoded by PointNet~\cite{qi2017pointnet} with point-wise MLP layers of $3\!\rightarrow\!64\!\rightarrow\!128\!\rightarrow\!256$, followed by max pooling and projection to a 64-D feature. The 8-D robot state is independently encoded into a 64-D feature, and the point-cloud and robot-state features are concatenated to form the observation condition.

The action generator is a conditional 1D U-Net operating on a 16-step, 8-D action sequence, with channel dimensions $[256,512,1024]$. We use 100 diffusion steps during training and 10 DDIM~\cite{song2020denoising} denoising steps during inference. At each policy query, the model predicts a 16-step action sequence, from which 8 actions are executed before replanning from the latest observations.

The policy is trained using AdamW~\cite{loshchilov2017decoupled} with a learning rate of $1\times10^{-4}$, $\beta=(0.95,0.999)$, weight decay $1\times10^{-6}$, and a batch size of 32. We use a 500-step warm-up followed by cosine learning-rate decay and train for up to 2000 epochs. An exponential moving average with a decay factor of $0.9$ is maintained throughout training. Both observations and actions are normalized to $[-1,1]$ based on the training-set statistics. The diffusion model is supervised with the mean-squared error between the predicted and ground-truth normalized action sequences.

The demonstrations are used for behavior cloning rather than reinforcement learning. Accordingly, no task reward is used for policy optimization. The environment reward is defined only by the binary task-success condition and is used for rollout evaluation and model selection.

\subsection{Evaluation Protocol}
During evaluation, each trained policy is executed in closed loop with a single simulated environment. At each policy query, the two most recent observations are used to predict an action sequence, of which eight actions are executed before the policy is queried again with updated observations. An episode is considered successful once the corresponding environment-specific success criterion described above is satisfied. We evaluate each policy over 100 episodes with different random seeds, and report the success rate as the percentage of successful episodes among the 100 evaluation episodes.

\subsection{Long-Horizon Scene-Level Demonstration}
In addition to the two object-level manipulation tasks, we evaluate whether a reconstructed interactive scene can support long-horizon embodied interaction. Specifically, the robot is required to pick up a red ball from the table, open the top drawer of a cabinet, and place the ball inside the drawer. Different from the object-level experiments, this experiment is intended as a qualitative feasibility demonstration rather than a policy success-rate benchmark. We therefore focus on whether a complete long-horizon interaction trajectory can be collected and executed within the reconstructed scene. As shown in Fig.~\ref{fig:embodied_demo}, the reconstructed scene supports the full sequence of interactions involving both a movable object and an articulated cabinet, demonstrating its potential for long-horizon scene-level robotic data collection.


\end{document}